%% file: main.tex
\documentclass[letterpaper]{article} 
\usepackage[ccby]{aaai2027}  
\usepackage[hyphens]{url}  
\usepackage{graphicx} 
\usepackage{natbib}  
\usepackage{caption} 
\usepackage{booktabs}
\usepackage{amsfonts}
\usepackage{amsmath}
\usepackage{amssymb}
\usepackage{amsthm}
\usepackage{nicefrac}
\usepackage{microtype}
\usepackage{colortbl}
\usepackage{array}
\usepackage{multirow}
\usepackage{algorithm}
\usepackage[noend]{algpseudocode}
\usepackage{tikz}
\usetikzlibrary{arrows.meta, positioning, calc, fit, backgrounds, decorations.pathreplacing}

\algrenewcommand\algorithmicrequire{\textbf{Input:}}
\algrenewcommand\algorithmicensure{\textbf{Output:}}

\newtheorem{lemma}{Lemma}

\newcommand{\ourscell}[1]{\cellcolor{gray!15}#1}
\newcommand{\best}[1]{\textbf{#1}}
\newcommand{\second}[1]{\underline{#1}}
\definecolor{gainblue}{RGB}{0,0,170}
\definecolor{figpink}{RGB}{217,150,148}
\definecolor{figpanel}{RGB}{235,241,222}
\newcommand{\gainpos}[1]{\hspace{0.05em}\raisebox{-0.25ex}{\scriptsize\textcolor{gainblue}{-#1}}}
\newcommand{\twolinehdr}[2]{\shortstack[c]{#1\\[-0.25ex]#2}}
\newcommand{\pairhdr}[2]{\twolinehdr{#1}{#2}}
\newcommand{\switchhdr}[2]{\twolinehdr{#1}{#2}}
\newcolumntype{Z}{w{c}{12mm}}

\newcommand{\tmp}[1]{\ourscell{#1}}
\newcommand{\tabstar}{\rlap{$^{*}$}}
\newcommand{\method}{PSD}
\newcommand{\methodfull}{Tailored Teaching: Parameter-Subset Optimization for Cross-Architecture Knowledge Distillation}

\title{\methodfull}
\author{Jiangcheng Song, Jixin Wang, Haodong Jing, Haiduo Huang,\\
Jin Cui, Pengju Ren, Yongqiang Ma, Nanning Zheng\corresponding}
\affiliations{
    State Key Laboratory of Human-Machine Hybrid Augmented Intelligence,\\
    Institute of Artificial Intelligence and Robotics, Xi'an Jiaotong University\\
    \{enone, vector, jinghd, huanghd, andycui\}@stu.xjtu.edu.cn,
    \{pengjuren, musayq, nnzheng\}@xjtu.edu.cn
}

\usepackage{bm}
\usepackage{makecell}
\usepackage{tabularx}
\usepackage{adjustbox}
\usepackage{placeins}

\newtheorem{theorem}{Theorem}
\newcommand{\secondbest}[1]{\underline{#1}}
\newcommand{\sg}{\operatorname{sg}}
\newcommand{\Pf}{\mathcal{P}_{f}}
\newcommand{\Pb}{\mathcal{P}_{b}}

\begin{document}

\maketitle

\begin{abstract}
Recent advances in cross-architecture knowledge distillation (CAKD) have primarily focused on what knowledge to transfer and where to align teacher and student representations.
However, most methods still optimize the student as a single parameter set, implicitly assuming that teacher-driven and label-driven losses update all reachable parameters under a uniform preference.
We revisit this assumption by examining gradient stability across student parameter subsets.
In heterogeneous students, teacher-driven and label-supervised gradients can exhibit different empirical cross-mini-batch stability profiles on front representation-oriented and back decision-proximal parameter groups.
Motivated by this asymmetry, we propose Parameter-Subset Distillation (\method{}), a training-time gradient-routing framework that preserves the baseline distillation objective while controlling which student parameter subsets receive its gradients.
PSD partitions the student into front and back parameter subsets.
It computes a teacher-heavy update for the front subset through the current back network as a fixed differentiable readout, and a task-heavy update for the back subset from a stop-gradient split representation.
PSD leaves the deployed student architecture unchanged and adds no inference-time overhead.
Experiments on CIFAR-100 and ImageNet-1K, together with transfer results on COCO object detection, show that PSD consistently complements diverse KD baselines and extends beyond image classification.
These results support parameter-subset gradient routing as a simple, complementary optimization dimension for cross-architecture distillation.
\end{abstract}

\section{Introduction}
\label{sec:intro}

Knowledge distillation (KD) improves compact neural networks by training a student under the supervision of a stronger teacher without changing the student's inference architecture~\citep{hinton2015distilling,romero2015fitnets}.
As visual backbones have diversified beyond convolutional networks to Vision Transformers and MLP-like architectures~\citep{he2016deep,dosovitskiy2021image,tolstikhin2021mlpmixer}, the strongest available teacher often belongs to a different architecture family from the deployment student.
This makes cross-architecture knowledge distillation (CAKD) increasingly relevant in practice.

CAKD is more challenging than homogeneous distillation because architectural mismatch extends beyond feature dimensionality.
Teacher and student may also organize their intermediate representations according to different geometries and semantic progressions.
For example, compared with CNNs, ViTs tend to aggregate global information earlier and exhibit more uniform representations across layers~\citep{raghu2021vision}.
Consequently, layers matched by depth or spatial resolution may still serve different functional roles.
Recent CAKD methods have improved cross-architecture transfer by redesigning the transferred knowledge or the alignment interface~\citep{hao2023one,zhang2025cross,fbt}.
However, they largely retain the same optimization scheme: once the distillation objective is defined, teacher-driven and label-supervised losses are jointly backpropagated through all reachable student parameters.

These architectural differences raise a further optimization question: should all student parameter subsets receive the same mixture of teacher and label supervision?
As shown in Figure~2, our subset-wise diagnostics reveal a front--back asymmetry: teacher-driven gradients exhibit higher empirical GSNR on the front parameter groups, whereas label-supervised gradients exhibit higher empirical GSNR on the back groups. This asymmetry has a direct coefficient interpretation. Under a standard mean-square criterion, the optimal linear multiplier of a stochastic gradient increases monotonically with its GSNR \citep{balles2018dissecting}, so a higher-GSNR source should be attenuated less. A common positive normalization to a fixed two-source coefficient budget preserves this ordering, thereby assigning the larger relative coefficient to the higher-GSNR source. The observed profile therefore favors teacher-driven supervision in the front groups and label-supervised supervision in the back groups. This destination-dependent preference cannot be captured by global scalar loss weights, which impose the same distillation-to-supervision ratio across parameter subsets.

To exploit this asymmetry, we propose Parameter-Subset Distillation (PSD), a training-time framework that assigns different supervision mixtures to student parameter subsets without changing the teacher, the student architecture, or the baseline distillation objective.
PSD splits the student into front and back parameter subsets.
The front subset receives a teacher-heavy update computed under a frozen back readout, whereas the back subset receives a task-heavy update computed from a stop-gradient split representation.
Because PSD changes only the training-time computation graph, the deployed student and its inference cost remain unchanged.
PSD therefore functions as a plug-in optimization layer rather than a new distillation objective.

Our contributions are summarized as follows.

\begin{itemize}
    \setlength{\itemsep}{0em}
    \setlength{\parsep}{0pt}
    \setlength{\topsep}{0em}
    \item We identify destination-dependent gradient reliability as an underexplored aspect of cross-architecture distillation and characterize how teacher-driven and label-supervised gradients vary in reliability across ordered student parameter groups.
    \item We propose Parameter-Subset Distillation (\method{}), a loss-agnostic training framework that applies a teacher-heavy update to the front subset and a task-heavy update to the back subset while preserving the baseline distillation objective, student architecture, and inference graph.
    \item We validate PSD as a plug-in optimization layer across logit-based, feature-based, relation-based, and CAKD-specific objectives on CIFAR-100 and ImageNet-1K, and further demonstrate its transferability to COCO object detection. PSD improves all evaluated objective/pair combinations.
\end{itemize}

\section{Related Work}
\label{sec:related}

\paragraph{KD objectives.}
Knowledge distillation (KD) improves a compact student using a stronger teacher while preserving the student's inference architecture.
Existing objectives transfer softened logits~\citep{hinton2015distilling}, intermediate features or attention~\citep{romero2015fitnets,zagoruyko2017paying,chen2021distilling}, contrastive or relational structures~\citep{tian2020contrastive,tung2019similarity,peng2019correlation,park2019relational}, and decoupled or local logit relations~\citep{zhao2022decoupled,xu2025local}.
Despite their different transfer targets, these methods typically optimize all reachable student parameters end to end.

\paragraph{Cross-architecture KD.}
CAKD must bridge mismatches in feature dimension, representation geometry, and inductive bias.
Early methods model information flow, introduce cross-attention mechanisms and projectors, or exploit complementary architectural biases~\citep{passalis2020heterogeneous,liu2022crossarchitecture,ren2022coadvise}.
Recent approaches redesign the transfer interface through logit projection in OFA~\citep{hao2023one}, cumulative spatial transfer in CSKD~\citep{zhao2023cumulative}, student-aware adaptation in PAT~\citep{lin2025perspective}, cross-attention projection and teacher-parameter perception in ScaleKD~\citep{scalekd}, redundancy suppression in RSD~\citep{zhang2025cross}, pre-transfer fusion in FBT~\citep{fbt}, or complementary shared logits in HCD~\citep{hcd}.
These methods mainly alter the transferred knowledge or the alignment interface.
In contrast, PSD preserves the host objective and changes which student parameters receive its gradients.

\paragraph{Optimization beyond transfer objectives.}
SCKD treats KD as multi-task learning and adapts teacher supervision according to task--distillation gradient directions~\citep{zhu2021student}.
Other approaches alter the training schedule or optimize objective components separately, including curriculum temperature~\citep{li2023curriculum}, source-wise task--distillation optimization in DOT~\citep{dot}, and component-wise logit optimization~\citep{deepkd}.
CrossKD reduces conflicting detection supervision by routing student-head features through a fixed teacher head~\citep{wang2024crosskd}, while generic multi-objective methods reshape interactions among loss gradients on shared parameters~\citep{yu2020gradient,wang2021gradient,liu2021conflict}.
PSD instead conditions the teacher-to-label mixture on the destination parameter subset.
It uses cross-mini-batch source stability to select a front--back boundary and is therefore distinct from transfer-objective redesign, detector-specific routing, and generic gradient-conflict resolution.

\section{Method}
\label{sec:method}

Figure 1 illustrates the overall PSD workflow, contrasting conventional uniform parameter optimization with GSNR-guided parameter-subset construction and subset-specific routing.

\begin{figure*}[t]
\centering
\includegraphics[width=0.92\textwidth]{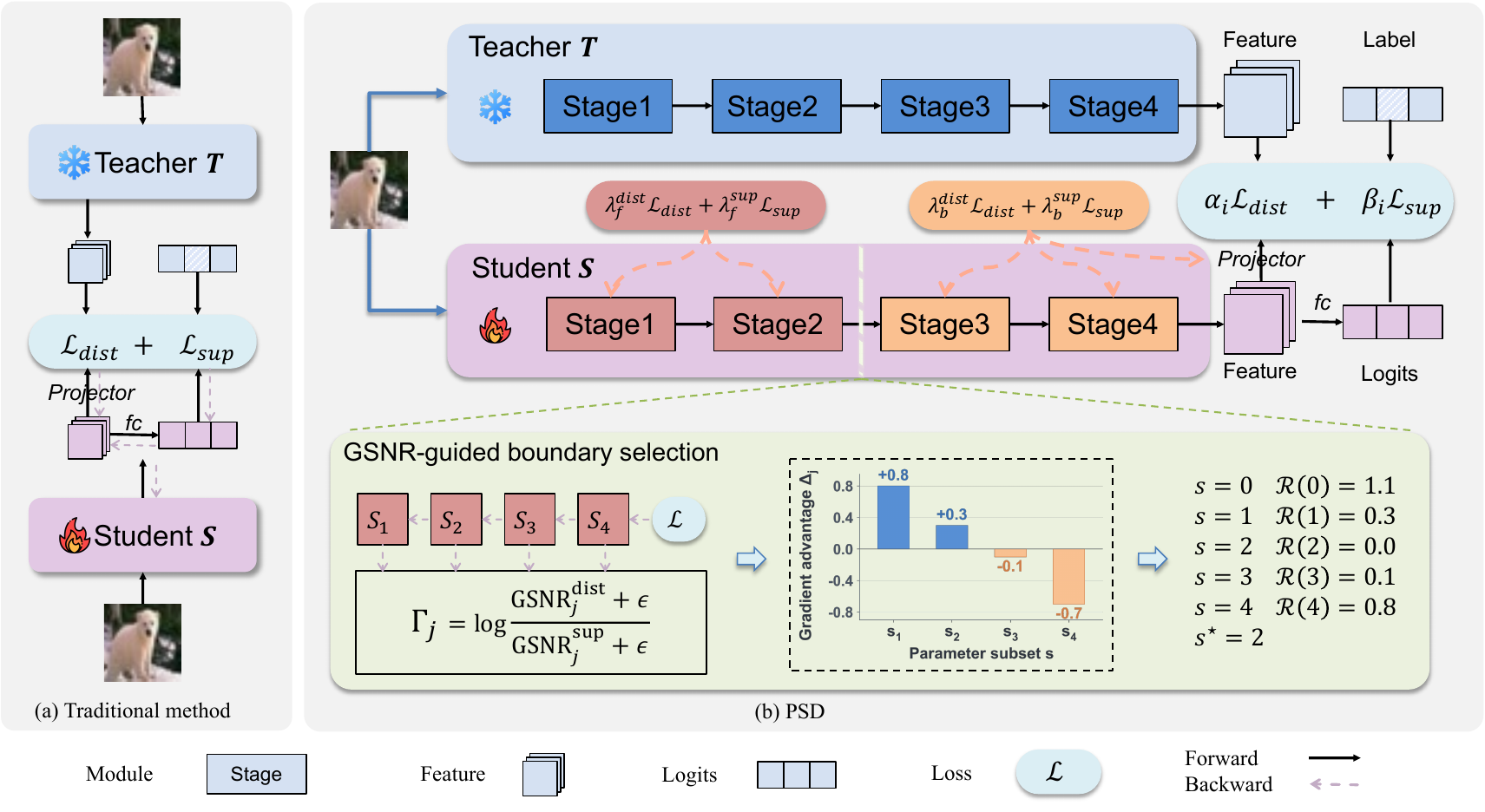}
\caption{Overview of Parameter-Subset Distillation (PSD).
(a) Conventional distillation optimizes the student as a single parameter set under a globally shared teacher-to-label weighting.
(b) PSD organizes the student into ordered parameter groups, selects the front--back boundary from the group-wise stability profile, and applies a teacher-heavy update to the front subset and a task-heavy update to the back subset.
The $\epsilon$ in the schematic denotes the log floor $\epsilon_{\log}$.
The two endpoint candidates $s=0$ and $s=M$ are omitted from the schematic for visual clarity.}
\label{fig:psd_overview}
\end{figure*}

\subsection{Preliminaries}
\label{sec:setup}

Let $T$ denote a frozen teacher and $S(\cdot;\theta)$ denote a student with deployable parameters $\theta$.
Given an input--label pair $(x,y)$, a baseline distiller $m$ optimizes
\begin{equation}
    \mathcal{L}^{(m)}_{\mathrm{base}}
    =
    \mathcal{L}_{\mathrm{sup}}(S(x;\theta),y)
    +
    \mathcal{L}^{(m)}_{\mathrm{dist}}(S,T;x,y),
    \label{eq:base_objective}
\end{equation}
where $\mathcal{L}_{\mathrm{sup}}$ is the label-supervised task loss and $\mathcal{L}^{(m)}_{\mathrm{dist}}$ is the original teacher-driven objective of method $m$.
The notation $\theta$ includes only deployable student parameters; training-only auxiliary parameters follow the baseline update rule and are omitted.
Under Eq.~\eqref{eq:base_objective}, every parameter group reached by both sources receives the same globally specified loss mixture, regardless of its role in the student.

Rather than manually fixing a front--back split, we partition the student parameters into $M$ ordered, disjoint groups along the forward direction,
\begin{equation}
    \theta = \bigcup_{j=1}^{M}\theta_j,
    \qquad
    \theta_i\cap\theta_j=\varnothing\quad(i\neq j),
    \label{eq:ordered_parameter_groups}
\end{equation}
Hierarchical architectures use their natural stages, whereas isotropic architectures use contiguous block groups.
All experiments use $M=4$ and the common candidate split-index set
$\mathcal{I}=\{0,1,2,3,4\}=\{0,\ldots,M\}$.
A candidate boundary $s\in\mathcal{I}$ induces the contiguous prefix and suffix
\begin{equation}
    \theta_{\leq s}=\bigcup_{j=1}^{s}\theta_j,
    \qquad
    \theta_{>s}=\bigcup_{j=s+1}^{M}\theta_j.
    \label{eq:candidate_boundary}
\end{equation}
Under the empty-union convention, $s=0$ gives $(\varnothing,\theta)$, whereas $s=M$ gives $(\theta,\varnothing)$.

\subsection{Gradient-Stability Diagnosis and Parameter-Subset Construction}
\label{sec:noise_motivation}\label{sec:noise-aware-routing}

PSD constructs the parameter subsets in two steps.
First, it measures how the relative cross-mini-batch stability of teacher-driven and label-supervised gradients varies with student depth.
It then selects a contiguous front--back boundary from the resulting group-wise profile.

\paragraph{Gradient-stability diagnosis.}
Building on the parameter-wise gradient signal-to-noise ratio (GSNR) of \citet{liu2020gsnr}, we adapt the statistic to vector-valued gradients aggregated within ordered parameter groups.
At a fixed warm-up checkpoint, we collect source-specific gradients from $K$ stochastic training mini-batches. The student uses the original training augmentations and remains in training mode. For each mini-batch, the supervised and distillation gradients are extracted from the same augmented batch and the same student forward realization:
\begin{equation}
    g_{j,k}^{q}
    =
    \nabla_{\theta_j}\mathcal{L}^{q}(\mathcal{B}_k),
    \qquad
    q\in\{\mathrm{dist},\mathrm{sup}\},
    \label{eq:group-gradient}
\end{equation}
where
\[
    \mathcal{L}^{\mathrm{dist}}=\mathcal{L}_{\mathrm{dist}}^{(m)},
    \qquad
    \mathcal{L}^{\mathrm{sup}}=\mathcal{L}_{\mathrm{sup}}.
\]
For each source $q$ and parameter group $\theta_j$, we compute the adapted GSNR as follows.
Writing $\mathbb{E}_k[\cdot]=K^{-1}\sum_{k=1}^{K}(\cdot)$, let $\bar g_j^q=\mathbb{E}_k[g_{j,k}^q]$, $u_j^q=\mathbb{E}_k[\|g_{j,k}^q\|_2^2]$, and $v_j^q=\mathbb{E}_k[\|g_{j,k}^q-\bar g_j^q\|_2^2]$.
Then
\begin{equation}
    \mathrm{GSNR}_{j}^{q}=
    \begin{cases}
        0, & u_j^q=0,\\[1mm]
        \displaystyle
        \frac{\left\|\bar g_j^q\right\|_2^2}
        {v_j^q+\epsilon_{\mathrm{rel}}u_j^q},
        & u_j^q>0.
    \end{cases}
\label{eq:gsnr-window}
\end{equation}
For a stochastic source gradient $G=\mu+\xi$, let $r=\|\mu\|_2^2/\mathbb{E}\|\xi\|_2^2$. The scalar minimizing $\mathbb{E}\|cG-\mu\|_2^2$ is $c^\star=r/(1+r)$, which is strictly increasing in $r$ \citep{balles2018dissecting}. Thus, higher GSNR supports a larger relative coefficient, i.e., less shrinkage of that source's stochastic gradient.
If source $q$ is unreachable from group $\theta_j$, then $u_j^q=0$ and its GSNR is defined as zero.
Otherwise, the numerator measures the persistent gradient component, and $\epsilon_{\mathrm{rel}}>0$ provides a relative stabilizer in the denominator.
Under any positive rescaling $\mathcal{L}^{q}\mapsto c\mathcal{L}^{q}$, all terms in the ratio scale by $c^2$; hence, GSNR is strictly scale invariant.
We use GSNR only to select a training-time contiguous partition whose front--back assignments best match the observed group-wise stability profile.
A complete derivation of the GSNR-to-coefficient ordering, including the budget-preserving normalization, is provided in Appendix~\ref{app:gsnr-ordering}.

\begin{figure}[t]
\centering
\includegraphics[width=\linewidth]{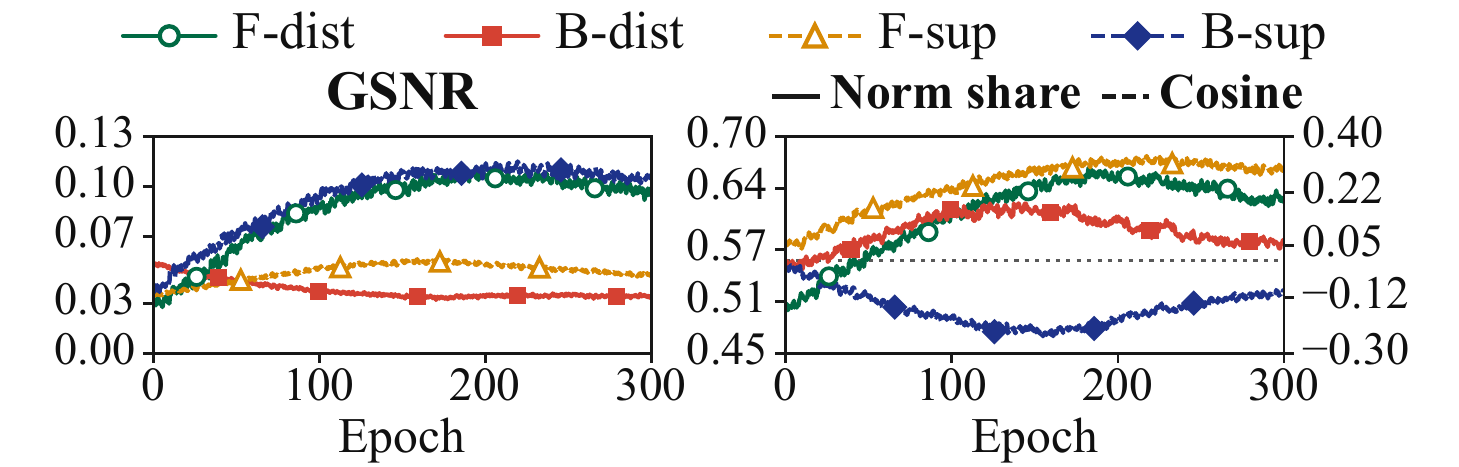}
\caption{
Gradient diagnostics at the final automatically selected boundary for the representative Swin-T $\rightarrow$ ResNet18 configuration.
F and B denote the resulting final front and back parameter subsets.
}
\label{fig:grad_diagnostics}\label{fig:gradient-diagnostics}
\end{figure}

Figure~2 shows this destination-dependent asymmetry for Swin-T $\rightarrow$ ResNet18. Appendix~\ref{app:diagnostic-trajectories} (Figure~\ref{fig:supp-gradient-diagnostics-three}) provides the full diagnostic trajectories for representative CNN-, Transformer-, and MLP-based students.
Teacher-driven gradients are more stable on F, whereas label-supervised gradients are more stable on B.
The distillation-gradient norm remains substantial on both subsets, so the reversal on B cannot be attributed solely to a vanishing teacher signal.
The lower supervised--distillation cosine on B also indicates weaker directional compatibility between the two sources.
This pattern motivates PSD: the GSNR profile determines the contiguous boundary, after which the front subset receives a teacher-heavy preference and the back subset receives a task-heavy preference.

\paragraph{GSNR-guided boundary selection.}
To determine the boundary automatically, the student is first trained for $E_w$ warm-up epochs using the original baseline objective.
At the resulting checkpoint, we evaluate Eq.~\eqref{eq:group-gradient} on $K$ training mini-batches and compute the group-wise GSNRs in Eq.~\eqref{eq:gsnr-window}.
The warm-up epochs are included in the original training schedule, and no validation accuracy is used for boundary selection.

We define the local source-stability gap as
\begin{equation}
    \Gamma_j
    =
    \log\!\left(\mathrm{GSNR}_{j}^{\mathrm{dist}}+\epsilon_{\log}\right)
    -
    \log\!\left(\mathrm{GSNR}_{j}^{\mathrm{sup}}+\epsilon_{\log}\right).
    \label{eq:quality-gap}
\end{equation}
Because both $\log(r+\epsilon_{\log})$ and $r/(1+r)$ are strictly increasing in $r$, $\Gamma_j>0$ implies $c_{j,\mathrm{dist}}^\star>c_{j,\mathrm{sup}}^\star$, whereas $\Gamma_j<0$ implies the reverse ordering. Thus, the stability gap determines which source should receive the larger relative coefficient on group $\theta_j$.
We use GSNR for boundary selection because it provides a source-specific scalar comparison and is strictly invariant to positive scalar rescaling of the corresponding source loss.

Because the stability-gap sequence may cross zero multiple times, a first- or last-crossing rule can be overly sensitive to local fluctuations.
For a candidate boundary $s\in\mathcal{I}$, PSD instead defines the supervision-mismatch regret
\begin{equation}
    \mathcal{R}(s)
    =
    \sum_{j=1}^{s}[-\Gamma_j]_+
    +
    \sum_{j=s+1}^{M}[\Gamma_j]_+,
    \qquad
    [a]_+=\max(a,0).
    \label{eq:boundary-regret}
\end{equation}
The first term penalizes groups with $\Gamma_j<0$ assigned to the teacher-heavy prefix, whereas the second penalizes groups with $\Gamma_j>0$ assigned to the task-heavy suffix.
PSD selects
\begin{equation}
\begin{aligned}
    s^\star
    &=
    \operatorname*{arg\,min}_{s\in\mathcal{I}}\mathcal{R}(s)
    \\
    &=
    \operatorname*{arg\,max}_{s\in\mathcal{I}}
    \sum_{j=1}^{s}\Gamma_j.
\end{aligned}
\label{eq:min-regret-boundary}
\end{equation}
The equivalence follows because
\[
    \mathcal{R}(s)=C_+-\sum_{j=1}^{s}\Gamma_j,
    \qquad
    C_+=\sum_{j=1}^{M}[\Gamma_j]_+,
\]
where $C_+$ is independent of $s$.
Thus, the optimal boundary can be found with an $\mathcal{O}(M)$ prefix scan and remains well defined even when the stability gap changes sign multiple times.
Including the empty prefix $\sum_{j=1}^{0}\Gamma_j=0$ makes an all-negative stability-gap profile select $s^\star=0$ and an all-positive stability-gap profile select $s^\star=M$.

Finally, the selected boundary defines
\begin{equation}
    \theta_f=\bigcup_{j=1}^{s^\star}\theta_j,
    \qquad
    \theta_b=\bigcup_{j=s^\star+1}^{M}\theta_j.
    \label{eq:selected-subsets}
\end{equation}
The selected boundary and the resulting parameter subsets remain fixed for the rest of training.
Architecture-specific parameter groupings and the complete one-time calibration protocol are provided in Appendix~\ref{sec:grouping_selection} (Tables~\ref{tab:architecture_grouping}--\ref{tab:unified_selection_settings}).

\begin{table*}[t]
\centering
{
\small
\setlength{\tabcolsep}{1mm}
\renewcommand{\arraystretch}{0.80}
\begin{tabular}{@{}llccccccccccccc@{}}
\toprule
\multirow{2}{*}{Teacher} & \multirow{2}{*}{Student}
& \multicolumn{2}{c}{From Scratch}
& \multicolumn{5}{c}{Logits-based}
& \multicolumn{6}{c}{Feature-based} \\
\cmidrule(lr){3-4}\cmidrule(lr){5-9}\cmidrule(lr){10-15}
& & T. & S. & KD & DKD & DIST & OFA & \ourscell{\scriptsize OFA+PSD} & FitNets & CC & RKD & CRD & RSD & \ourscell{\scriptsize RSD+PSD} \\
\midrule
\multicolumn{15}{l}{\textit{CNN-based students}} \\
Swin-T      & ResNet18    & 89.26 & 74.01 & 78.74 & 80.26 & 77.75 & 80.54 & \tmp{81.43} & 78.87 & 74.19 & 74.11 & 77.63 & \second{83.92} & \tmp{\textbf{84.40}} \\
ViT-S       & ResNet18    & 92.44 & 74.01 & 77.26 & 78.10 & 76.49 & 80.15 & \tmp{80.92} & 77.71 & 74.26 & 73.72 & 76.60 & \second{81.50} & \tmp{\textbf{82.32}} \\
Mixer-B/16  & ResNet18    & 87.62 & 74.01 & 77.79 & 78.67 & 76.36 & 79.39 & \tmp{80.31} & 77.15 & 74.26 & 73.75 & 76.42 & \second{81.85} & \tmp{\textbf{82.48}} \\
Swin-T      & MobileNetV2 & 89.26 & 73.68 & 74.68 & 71.07 & 72.89 & 80.98 & \tmp{82.38} & 74.28 & 71.19 & 69.00 & 79.80 & \second{83.68} & \tmp{\textbf{84.25}} \\
ViT-S       & MobileNetV2 & 92.44 & 73.68 & 72.77 & 69.80 & 72.54 & 78.45 & \tmp{79.57} & 73.54 & 70.67 & 68.46 & 78.14 & \second{81.68} & \tmp{\textbf{82.33}} \\
Mixer-B/16  & MobileNetV2 & 87.62 & 73.68 & 73.33 & 70.20 & 73.26 & 78.78 & \tmp{80.01} & 73.78 & 70.73 & 68.95 & 78.15 & \second{81.74} & \tmp{\textbf{82.49}} \\
\midrule
\multicolumn{15}{l}{\textit{Transformer-based students}} \\
ConvNeXt-T  & DeiT-T      & 88.42 & 68.00 & 72.99 & 74.60 & 73.55 & 75.76 & \tmp{77.79} & 60.78 & 68.01 & 69.79 & 65.94 & \second{82.46} & \tmp{\textbf{82.87}} \\
Mixer-B/16  & DeiT-T      & 87.62 & 68.00 & 71.36 & 73.44 & 71.67 & 73.90 & \tmp{75.84} & 71.05 & 68.13 & 69.89 & 65.35 & \second{78.50} & \tmp{\textbf{80.01}} \\
ConvNeXt-T  & Swin-P      & 88.42 & 72.63 & 76.44 & 76.80 & 76.41 & 78.32 & \tmp{79.10} & 24.06 & 72.63 & 71.73 & 67.09 & \second{82.21} & \tmp{\textbf{82.64}} \\
Mixer-B/16  & Swin-P      & 87.62 & 72.63 & 75.93 & 76.39 & 75.85 & 78.93 & \tmp{80.18} & 75.20 & 73.32 & 70.82 & 67.03 & \second{81.28} & \tmp{\textbf{81.80}} \\
\midrule
\multicolumn{15}{l}{\textit{MLP-based students}} \\
ConvNeXt-T  & ResMLP-S12  & 88.42 & 66.56 & 72.25 & 73.22 & 71.93 & 81.22 & \tmp{82.47} & 45.47 & 67.70 & 65.82 & 63.35 & \second{84.21} & \tmp{\textbf{84.78}} \\
Swin-T      & ResMLP-S12  & 89.26 & 66.56 & 71.89 & 72.82 & 71.35 & 80.63 & \tmp{82.26} & 63.12 & 68.37 & 64.66 & 61.72 & \second{82.67} & \tmp{\textbf{84.47}} \\
\midrule
\multicolumn{2}{l}{Avg. gain over S.} & -- & - & +3.17 & +3.16 & +2.72 & +7.47 & \tmp{+8.73} & -5.20 & -0.33 & -1.40 & -0.02 & \second{+10.69} & \tmp{\textbf{+11.45}} \\
\bottomrule
\end{tabular}
}
\caption{CAKD Top-1 accuracies (\%) on CIFAR-100. The gray-shaded OFA+PSD and RSD+PSD columns report PSD plug-in results. \textbf{Bold} and \underline{underlined} entries mark the best and second-best student-side distillation results in each row.}
\label{tab:cifar_main}
\end{table*}

\subsection{Parameter-Subset Routing}
\label{sec:framework}

\subsubsection{Projected Gradient Update.}

Let $P_f$ and $P_b$ denote the projections onto the front and back student parameters, respectively:
\begin{equation}
    P_f g=(g_{\theta_f},0),
    \qquad
    P_b g=(0,g_{\theta_b}).
    \label{eq:subset-projections}
\end{equation}
At $s^\star=0$ and $s^\star=M$, the nonzero projection acts on the entire student, with $(P_f,P_b)=(0,I)$ and $(I,0)$, respectively.
PSD defines the routed student gradient as
\begin{equation}
\begin{aligned}
    g_{\mathrm{PSD}}
    ={}&P_f\!\left(
        \lambda_f^{\mathrm{dist}}\nabla_{\theta}\mathcal{L}^{(m)}_{\mathrm{dist}}
        +\lambda_f^{\mathrm{sup}}\nabla_{\theta}\mathcal{L}_{\mathrm{sup}}
    \right)
    \\
    &+P_b\!\left(
        \lambda_b^{\mathrm{dist}}\nabla_{\theta}\mathcal{L}^{(m)}_{\mathrm{dist}}
        +\lambda_b^{\mathrm{sup}}\nabla_{\theta}\mathcal{L}_{\mathrm{sup}}
    \right).
\end{aligned}
\label{eq:routed-student-gradient}
\end{equation}
All gradient components are accumulated before a single optimizer step.
For an internal boundary, the front-path gradient is computed through the current back network, which remains a differentiable readout, while gradient components on $\theta_b$ are discarded.
On the back path, the current split representation is reused with stop-gradient, preventing gradients from propagating into $\theta_f$.
These routing operations do not modify the inference graph.

\subsubsection{Subset-Specific Supervision Preference.}

The GSNR comparison determines the ordering of the two source coefficients rather than their exact magnitudes. To avoid overreacting to finite-calibration estimates, PSD retains only this ordering and implements it as a bounded, symmetric perturbation of the baseline source mixture:
\begin{equation}
\begin{aligned}
    \lambda_f^{\mathrm{dist}}&=1+\alpha,
    &\lambda_f^{\mathrm{sup}}&=1-\alpha,\\
    \lambda_b^{\mathrm{dist}}&=1-\alpha,
    &\lambda_b^{\mathrm{sup}}&=1+\alpha,
\end{aligned}
\label{eq:balanced-routing-parameterization}
\end{equation}
where $0<\alpha<1$ controls the contrast between the front and back supervision preferences.
This parameterization ensures
\begin{equation}
    \lambda_f^{\mathrm{dist}}>\lambda_f^{\mathrm{sup}},
    \qquad\text{and}\qquad
    \lambda_b^{\mathrm{sup}}>\lambda_b^{\mathrm{dist}}.
\label{eq:subset-preference-condition}
\end{equation}
Here, GSNR determines which source receives the larger coefficient, while $\alpha$ controls how strongly that ordering is expressed.
Thus, the front subset is teacher-heavy, whereas the back subset is task-heavy.

\subsubsection{Non-Separability from Scalar Reweighting.}

PSD is not equivalent to conventional global loss reweighting.
Suppose the distillation and supervised objectives use global source weights $\lambda^{\mathrm{dist}}$ and $\lambda^{\mathrm{sup}}$, while the two parameter subsets use learning-rate multipliers $\mu_f$ and $\mu_b$.
The corresponding coefficient matrix is
\begin{equation}
\begin{aligned}
    A_{\mathrm{rw}}
    &=
    \begin{bmatrix}
        \mu_f\lambda^{\mathrm{dist}} & \mu_f\lambda^{\mathrm{sup}} \\
        \mu_b\lambda^{\mathrm{dist}} & \mu_b\lambda^{\mathrm{sup}}
    \end{bmatrix}
    =
    \begin{bmatrix}
        \mu_f \\
        \mu_b
    \end{bmatrix}
    \begin{bmatrix}
        \lambda^{\mathrm{dist}} & \lambda^{\mathrm{sup}}
    \end{bmatrix}.
\end{aligned}
\label{eq:scalar-reweighting-matrix}
\end{equation}
Hence, $\operatorname{rank}(A_{\mathrm{rw}})\leq1$, and the relative source preference is identical on both subsets:
\begin{equation}
    \frac{A^{\mathrm{rw}}_{f,\mathrm{sup}}}{A^{\mathrm{rw}}_{f,\mathrm{dist}}}
    =
    \frac{A^{\mathrm{rw}}_{b,\mathrm{sup}}}{A^{\mathrm{rw}}_{b,\mathrm{dist}}}.
    \label{eq:scalar-identical-preference}
\end{equation}
Global source weights can change the overall balance between distillation and supervision, while subset-wise learning-rate multipliers can change the total update magnitude.
Their combination, however, cannot assign different distillation-to-supervision ratios to the front and back subsets.

In contrast, for an internal selected boundary $0<s^\star<M$, PSD induces
\begin{equation}
    A_{\mathrm{PSD}}
    =
    \begin{bmatrix}
        1+\alpha & 1-\alpha \\
        1-\alpha & 1+\alpha
    \end{bmatrix}.
    \label{eq:psd-coefficient-matrix}
\end{equation}
Its determinant is
\begin{equation}
    \det(A_{\mathrm{PSD}})=4\alpha>0,
    \label{eq:psd-coefficient-determinant}
\end{equation}
so $A_{\mathrm{PSD}}$ has rank two and is non-separable.
Therefore, PSD cannot be reduced to global source-wise loss weighting or source-independent parameter-subset learning-rate scaling.
The rank-two result applies only when $0<s^\star<M$; the two endpoints correspond to single-destination controls.
Appendix~\ref{app:coefficient-view}--\ref{app:projection} generalizes this argument to the source--destination coefficient view and proves that non-degenerate gradient projection cannot be implemented by scalar reweighting.


\begin{table*}[t]
\centering
{
\small
\setlength{\tabcolsep}{1mm}
\renewcommand{\arraystretch}{0.80}
\begin{tabular}{@{}llccccccccccccc@{}}
\toprule
\multirow{2}{*}{Teacher} & \multirow{2}{*}{Student}
& \multicolumn{2}{c}{From Scratch}
& \multicolumn{5}{c}{Logits-based}
& \multicolumn{6}{c}{Feature-based} \\
\cmidrule(lr){3-4}\cmidrule(lr){5-9}\cmidrule(lr){10-15}
& & T. & S. & KD & DKD & DIST & OFA & \ourscell{\scriptsize OFA+PSD} & FitNets & CC & RKD & CRD & RSD & \ourscell{\scriptsize RSD+PSD} \\
\midrule
\multicolumn{15}{l}{\textit{CNN-based students}} \\
DeiT-T      & ResNet18    & 72.19 & 69.75 & 70.22 & 69.39 & 70.64 & 71.34 & \tmp{71.67} & 70.44 & 69.77 & 69.47 & 69.25 & \second{71.70} & \tmp{\textbf{72.02}} \\
Swin-T      & ResNet18    & 81.35 & 69.75 & 71.14 & 71.10 & 70.91 & 71.85 & \tmp{\second{72.13}} & 71.18 & 70.07 & 68.89 & 69.09 & \second{72.13} & \tmp{\textbf{72.47}} \\
Mixer-B/16  & ResNet18    & 76.55 & 69.75 & 70.89 & 69.89 & 70.66 & 71.38 & \tmp{\second{71.55}} & 70.78 & 70.05 & 69.46 & 68.40 & 71.41 & \tmp{\textbf{71.66}} \\
DeiT-T      & MobileNetV2 & 72.19 & 68.87 & 70.87 & 70.14 & 71.08 & 71.39 & \tmp{71.65} & 70.95 & 70.69 & 69.72 & 69.60 & \second{72.18} & \tmp{\textbf{72.52}} \\
Swin-T      & MobileNetV2 & 81.35 & 68.87 & 72.05 & 71.71 & 71.76 & 72.32 & \tmp{\textbf{72.78}} & 71.75 & 70.69 & 67.52 & 69.58 & 72.36 & \tmp{\second{72.68}} \\
Mixer-B/16  & MobileNetV2 & 76.55 & 68.87 & 71.92 & 70.93 & 71.74 & 72.12 & \tmp{\textbf{72.40}} & 71.59 & 70.79 & 69.86 & 68.89 & 71.90 & \tmp{\second{72.29}} \\
\midrule
\multicolumn{15}{l}{\textit{Transformer-based students}} \\
ResNet50    & DeiT-T      & 80.33 & 72.17 & 75.10 & 75.60\tabstar & 75.13\tabstar & 76.55\tabstar & \tmp{\textbf{76.84}\tabstar} & 75.84 & 72.56 & 72.06 & 68.53 & 76.17\tabstar & \tmp{\second{76.56}\tabstar} \\
ConvNeXt-T  & DeiT-T      & 82.05 & 72.17 & 74.00 & 73.95 & 74.07 & 74.41 & \tmp{\second{74.73}} & 70.45 & 73.12 & 71.47 & 69.18 & 74.46 & \tmp{\textbf{74.89}} \\
Mixer-B/16  & DeiT-T      & 76.55 & 72.17 & 74.16 & 72.82 & 74.22 & 74.46 & \tmp{\textbf{74.76}} & 74.38 & 72.82 & 72.24 & 68.23 & 74.26 & \tmp{\second{74.68}} \\
ResNet50    & Swin-N      & 80.33 & 75.53 & 77.58 & 78.23\tabstar & 77.95\tabstar & 78.64\tabstar & \tmp{\second{78.91}\tabstar} & 78.33 & 76.05 & 75.90 & 73.90 & 78.78\tabstar & \tmp{\textbf{79.13}\tabstar} \\
ConvNeXt-T  & Swin-N      & 82.05 & 75.53 & 77.15 & 77.00 & 77.25 & 77.50 & \tmp{\second{77.83}} & 74.81 & 75.79 & 75.48 & 74.15 & 77.70 & \tmp{\textbf{78.08}} \\
Mixer-B/16  & Swin-N      & 76.55 & 75.53 & 76.26 & 75.03 & 76.54 & 76.63 & \tmp{\second{76.92}} & 76.17 & 75.81 & 75.52 & 73.38 & 76.55 & \tmp{\textbf{76.93}} \\
\midrule
\multicolumn{15}{l}{\textit{MLP-based students}} \\
ResNet50    & ResMLP-S12  & 80.33 & 76.65 & 77.41 & 78.23\tabstar & 77.71\tabstar & 78.53\tabstar & \tmp{\textbf{78.81}\tabstar} & 78.13 & 76.21 & 75.45 & 73.23 & 78.32\tabstar & \tmp{\second{78.69}\tabstar} \\
ConvNeXt-T  & ResMLP-S12  & 82.05 & 76.65 & 76.84 & 77.23 & 77.24 & 77.53 & \tmp{77.84} & 74.69 & 75.79 & 75.28 & 73.57 & \second{78.41} & \tmp{\textbf{78.82}} \\
Swin-T      & ResMLP-S12  & 81.35 & 76.65 & 76.67 & 76.99 & 77.25 & 77.31 & \tmp{\second{77.65}} & 76.48 & 76.15 & 75.10 & 73.40 & 77.61 & \tmp{\textbf{78.01}} \\
\midrule
\multicolumn{2}{l}{Avg. gain over S.} & -- & - & +1.56 & +1.29 & +1.68 & +2.20 & \tmp{\second{+2.50}} & +1.14 & +0.50 & -0.37 & -1.77 & +2.34 & \tmp{\textbf{+2.70}} \\
\bottomrule
\end{tabular}
}
\caption{CAKD Top-1 accuracies (\%) on ImageNet-1K. The gray-shaded OFA+PSD and RSD+PSD columns report PSD plug-in results. $^*$ denotes results achieved by combining with FitNets~\citep{romero2015fitnets} following OFA~\citep{hao2023one}. \textbf{Bold} and \underline{underlined} entries mark the best and second-best student-side distillation results in each row.}
\label{tab:imagenet_main}
\end{table*}

\begin{table*}[t]
\centering
{
\small
\setlength{\tabcolsep}{1mm}
\renewcommand{\arraystretch}{0.80}
\begin{tabular}{@{}llccccccccccccc@{}}
\toprule
Teacher & Student & T. & S. & KD & DKD & DIST & OFA & \ourscell{\scriptsize OFA+PSD} & AT & OFD & RKD & CRD & RSD & \ourscell{\scriptsize RSD+PSD} \\
\midrule
ResNet34 & ResNet18 & 73.31 & 69.75 & 70.66 & 71.70 & 72.07 & 72.10 & \ourscell{\second{72.38}} & 70.69 & 70.81 & 71.34 & 71.17 & 72.18 & \ourscell{\textbf{72.40}} \\
ResNet50 & MobileNetV1 & 76.16 & 68.87 & 68.58 & 72.05 & 73.24 & 73.28 & \ourscell{\textbf{73.58}} & 69.56 & 71.25 & 71.32 & 71.37 & 73.08 & \ourscell{\second{73.34}} \\
\bottomrule
\end{tabular}
}
\caption{
CNN-to-CNN distillation results on ImageNet-1K.
Results are Top-1 accuracies (\%).
KD, DKD, DIST, OFA, and OFA+PSD are logit-space methods; AT, OFD, RKD, CRD, RSD, and RSD+PSD are feature- or relation-level methods.
\textbf{Bold} and \underline{underlining} indicate the best and second-best student results in each row.
}
\label{tab:same_architecture}\label{tab:cnn_to_cnn_imagenet}
\end{table*}

\section{Experiments}
\label{sec:experiments}\label{sec:exp}\label{sec:analysis}

\subsection{Experimental Setup}
\label{sec:exp_setup}

\paragraph{Datasets.}
We evaluate PSD on CIFAR-100~\citep{krizhevsky2009learning}
and ImageNet-1K~\citep{deng2009imagenet} for image
classification, and on COCO 2017~\citep{lin2014coco} for object detection.
We report top-1 accuracy for classification.
For object detection, models are trained on COCO train2017
and evaluated on val2017 using box AP,
AP$_{50}$, and AP$_{75}$.

\paragraph{Models.}
For image classification, we consider 12 heterogeneous
teacher--student pairs on CIFAR-100 and 15 pairs on
ImageNet-1K, spanning CNN-, Transformer-, and MLP-like
architectures under the pair protocols of OFA and RSD.
We also evaluate two CNN-to-CNN pairs on
ImageNet-1K to assess PSD in a same-family setting.
Across these pairs, we use ResNet~\citep{he2016deep},
DeiT~\citep{touvron2021training}, Swin Transformer~\citep{liu2021swin},
MobileNetV1~\citep{howard2017mobilenets},
MobileNetV2~\citep{sandler2018mobilenetv2},
ConvNeXt~\citep{liu2022convnet}, ViT~\citep{dosovitskiy2021image},
MLP-Mixer~\citep{tolstikhin2021mlpmixer}, and
ResMLP~\citep{touvron2023resmlp} architectures.
For object detection, Swin-T serves as the teacher backbone,
while ResNet18 and MobileNetV2 serve as the student
backbones under Faster R-CNN~\citep{ren2015faster} with
FPN~\citep{lin2017fpn}.
\paragraph{Baselines.}
For image classification, we compare with representative
generic distillation methods, including KD~\citep{hinton2015distilling},
DKD~\citep{zhao2022decoupled}, DIST~\citep{huang2022knowledge},
FitNets~\citep{romero2015fitnets}, CC~\citep{peng2019correlation},
RKD~\citep{park2019relational}, and CRD~\citep{tian2020contrastive},
together with the cross-architecture methods OFA~\citep{hao2023one}
and RSD~\citep{zhang2025cross}. The same-architecture comparison
in Table~\ref{tab:same_architecture} additionally includes
AT~\citep{zagoruyko2017paying} and OFD~\citep{heo2019overhaul}. In the main
classification tables, we apply PSD to OFA and RSD, denoted OFA+PSD and
RSD+PSD, respectively. For object detection, we compare with
KD~\citep{hinton2015distilling}, OFA~\citep{hao2023one},
FitNets~\citep{romero2015fitnets}, and PAT~\citep{lin2025perspective}, and evaluate
PSD as OFA+PSD and PAT+PSD.

Tables~1--2 focus on PSD with OFA and RSD. Appendix~\ref{app:full_tables} reports the full
nine-objective plug-in evaluation and all cross-architecture pair-level
results (Tables~S5--S11); PSD entries are three-seed means, with
variability summarized in Table~\ref{tab:plugin-summary}.

\subsection{Main Results}
\label{sec:main_results}

\paragraph{Results on CIFAR-100.}
Table~\ref{tab:cifar_main} presents the results on 12 heterogeneous teacher--student pairs covering CNN-, Transformer-, and MLP-based students.
PSD consistently improves both OFA and RSD across all evaluated configurations, with average gains of 1.26 and 0.76 percentage points, respectively.
In particular, OFA+PSD gains up to 2.03 percentage points on ConvNeXt-T $\rightarrow$ DeiT-T, while RSD+PSD gains up to 1.80 points on Swin-T $\rightarrow$ ResMLP-S12.
Moreover, RSD+PSD obtains the best student-side accuracy on all 12 pairs.
These results show that parameter-subset routing complements both logit- and feature-based distillation objectives across diverse architecture pairs without changing their original formulations.

\paragraph{Results on ImageNet-1K.}
Table~\ref{tab:imagenet_main} reports the results on 15 heterogeneous teacher--student pairs under the more challenging ImageNet-1K setting.
Across the stronger baselines and large-scale training settings, PSD improves every evaluated configuration, with average gains of 0.30 percentage points over OFA and 0.36 points over RSD.
The gains span CNN-, Transformer-, and MLP-based students, including 0.46 percentage points for Swin-T $\rightarrow$ MobileNetV2 with OFA+PSD and 0.43 points for ConvNeXt-T $\rightarrow$ DeiT-T with RSD+PSD.
Although the absolute margins are smaller than those on CIFAR-100, their consistency suggests that PSD is not limited to small-scale benchmarks and remains beneficial for large-scale cross-architecture distillation.

\subsection{Further Analysis}
\label{sec:further_analysis}\label{sec:mechanism}\label{sec:sensitivity}\label{sec:split}\label{sec:ablation}

\paragraph{CNN-to-CNN Evaluation.}
We further evaluate \method{} on two relatively homogeneous CNN-to-CNN pairs.
As shown in Table~\ref{tab:same_architecture}, \method{} still yields consistent gains in this setting, indicating that parameter-subset routing is not restricted to strongly heterogeneous cross-paradigm pairs.
However, the gains are more moderate than those on the more heterogeneous cross-architecture pairs.
A plausible explanation is that cross-paradigm pairs exhibit larger discrepancies in feature geometry, inductive bias, and stage semantics, which may induce stronger variation in source stability across student parameter subsets.
These results indicate that \method{} can also benefit same-family pairs, although its gains are larger in the cross-architecture setting for which it was designed.

\paragraph{Object detection on COCO.}
We further evaluate PSD on COCO using Faster R-CNN with FPN, with Swin-T as the teacher backbone and ResNet18 or MobileNetV2 as the student backbone.
As shown in Table~\ref{tab:detection_transfer}, OFA+PSD improves OFA by 1.54 and 0.26 AP on the two pairs, respectively, while PAT+PSD improves PAT by 0.55 and 0.67 AP.
PAT+PSD achieves the best AP, AP$_{50}$, and AP$_{75}$ on both pairs, supporting its applicability beyond image classification, particularly to object detection.

\begin{table}[t]
\centering
{
\footnotesize
\setlength{\tabcolsep}{0pt}
\renewcommand{\arraystretch}{0.96}
\begin{tabular}{@{}w{c}{14mm}|*{3}{w{c}{11.2mm}}|*{3}{w{c}{11.2mm}}@{}}
\toprule
& \multicolumn{3}{c|}{Swin-T to ResNet18}
& \multicolumn{3}{c}{Swin-T to MobileNetV2} \\
& AP & AP$_{50}$ & AP$_{75}$ & AP & AP$_{50}$ & AP$_{75}$ \\
\midrule
Teacher & 45.14 & 67.09 & 49.25 & 45.14 & 67.09 & 49.25 \\
Student & 33.26 & 53.61 & 35.26 & 29.47 & 48.87 & 30.90 \\
\midrule
KD      & 34.07 & 55.26 & 36.48 & 31.46 & 52.40 & 32.74 \\
OFA     & 33.37 & 54.98 & 35.13 & 31.69 & 52.91 & 32.88 \\
\rowcolor{gray!15}
\textbf{OFA+PSD} & 34.91 & 55.34 & 35.27 & 31.95 & 53.82 & 33.70 \\
\midrule
FitNet  & 35.23 & 56.09 & 37.31 & 32.48 & 52.62 & 34.67 \\
PAT     & \underline{35.62} & \underline{56.67} & \underline{38.04} & \underline{32.97} & \underline{54.18} & \underline{35.08} \\
\rowcolor{gray!15}
\textbf{PAT+PSD} & \textbf{36.17} & \textbf{57.36} & \textbf{38.28} & \textbf{33.64} & \textbf{55.02} & \textbf{35.94} \\
\bottomrule
\end{tabular}
}
\caption{Results (\%) on COCO based on Faster R-CNN with FPN. Gray-shaded rows denote PSD applied to OFA and PAT, respectively. \textbf{Bold} and \underline{underlining} indicate the best and second-best student results.}
\label{tab:detection_transfer}
\end{table}

\begin{table}[t]
\centering
{
\footnotesize
\setlength{\tabcolsep}{0mm}
\renewcommand{\arraystretch}{0.82}
\begin{tabular*}{\linewidth}{@{}w{c}{21mm}|@{\hspace{1.8mm}}c@{\extracolsep{\fill}}cc@{}}
\toprule
\multicolumn{4}{@{}l}{\textit{(a) GSNR-guided boundary selection}} \\
\midrule
\raisebox{0.6ex}{Boundary} & \pairhdr{Swin-T}{ResNet18} & \pairhdr{Mixer-B/16}{DeiT-T} & \pairhdr{ConvNeXt-T}{ResMLP-S12} \\
\midrule
$s=0$ & $83.85$ & $78.49$ & $84.15$ \\
$s=1$ & 84.07 & 79.63 & 84.39 \\
$s=2$ & \textbf{84.40} & \textbf{80.01} & 84.64 \\
$s=3$ & 84.09 & 79.43 & \textbf{84.78} \\
$s=4$ & $83.71$ & $78.56$ & $84.03$ \\
\textbf{Ours} & \textbf{84.40 ($s^\star=2$)} & \textbf{80.01 ($s^\star=2$)} & \textbf{84.78 ($s^\star=3$)} \\
\bottomrule
\end{tabular*}
\par
\begin{tabular*}{\linewidth}{@{}w{c}{10.5mm}w{c}{10.5mm}|@{\hspace{1.8mm}}c@{\extracolsep{\fill}}cc@{}}
\multicolumn{5}{@{}l}{\textit{(b) Component ablation}} \\
\midrule
\switchhdr{Front}{spec.} & \switchhdr{Back}{spec.} & \pairhdr{Swin-T}{ResNet18} & \pairhdr{Mixer-B/16}{DeiT-T} & \pairhdr{ConvNeXt-T}{ResMLP-S12} \\
\midrule
\checkmark & \checkmark & \textbf{84.40} & \textbf{80.01} & \textbf{84.78} \\
- & \checkmark & 84.24\gainpos{0.16} & 79.33\gainpos{0.68} & 84.55\gainpos{0.23} \\
\checkmark & - & 84.28\gainpos{0.12} & 79.27\gainpos{0.74} & 84.60\gainpos{0.18} \\
- & - & 83.92\gainpos{0.48} & 78.50\gainpos{1.51} & 84.21\gainpos{0.57} \\
\bottomrule
\end{tabular*}
\par
\begin{tabular*}{\linewidth}{@{}w{c}{21mm}|@{\hspace{1.8mm}}c@{\extracolsep{\fill}}cc@{}}
\multicolumn{4}{@{}l}{\textit{(c) Sensitivity to routing contrast $\alpha$}} \\
\midrule
$\alpha$ & \pairhdr{Swin-T}{ResNet18} & \pairhdr{Mixer-B/16}{DeiT-T} & \pairhdr{ConvNeXt-T}{ResMLP-S12} \\
\midrule
$0$ & 83.92 & 78.50 & 84.21 \\
$0.05$ & 84.08 & 78.83 & 84.25 \\
$0.2$ & \textbf{84.40} & \textbf{80.01} & \textbf{84.78} \\
$0.5$ & 83.87 & 78.64 & 83.99 \\
\bottomrule
\end{tabular*}
}
\caption{\textbf{Analysis of parameter-subset construction and routing on three representative CIFAR-100 configurations.}
(a) Three internal boundaries plus the two endpoint candidates $s=0$ (all back) and $s=M$ (all front).
(b) Component ablations use the same GSNR-selected boundary $s^\star$. The row with both specializations disabled uses the original baseline objective $\mathcal{L}_{\mathrm{dist}}+\mathcal{L}_{\mathrm{sup}}$.
(c) Routing-contrast sensitivity at $s^\star$.}
\label{tab:routing_ablation}\label{tab:core_ablation}\label{tab:core-ablation}
\end{table}

\paragraph{GSNR-guided boundary selection.}
Table~\ref{tab:core_ablation}(a) covers three internal boundaries and endpoints $s\in\{0,M\}$.
All variants share the warm-up checkpoint, routing coefficients, optimizer, and schedule; only boundary choice differs.
The fixed variants use a prespecified boundary $s$, whereas PSD selects $s^\star$ using Eq.~\eqref{eq:min-regret-boundary}, without validation accuracy or separate training of every candidate split.
For the three representative configurations, the GSNR-based selector chooses $s^\star=[2,2,3]$; each choice matches the best of the five evaluated boundaries.

\paragraph{Component ablation.}
Table~\ref{tab:core_ablation}(b) ablates the front and back specializations at the GSNR-selected boundary $s^\star$.
Disabling either one restores only its routing row to the uniform preference $(1.0,1.0)$, preserving the coefficient budget.
Removing the front or back specialization lowers average accuracy by 0.36 or 0.35 points, respectively; disabling both recovers the baseline $\mathcal{L}_{\mathrm{dist}}+\mathcal{L}_{\mathrm{sup}}$ and reduces accuracy by 0.48, 1.51, and 0.57 points (0.85 on average).
The full configuration performs best on all three pairs, confirming that the two preferences are complementary.

\paragraph{Sensitivity to routing contrast.}
Table~\ref{tab:core_ablation}(c) varies $\alpha$ while keeping the GSNR-selected boundary and all other settings fixed.
The default $\alpha=0.2$ performs best on all three configurations; a mild contrast of $0.05$ already improves over uniform coefficients, whereas the stronger $\alpha=0.5$ setting degrades performance.
This pattern supports a bounded, moderate routing contrast rather than aggressive source reweighting.

\begin{figure}[H]
\centering
\includegraphics[width=\columnwidth]{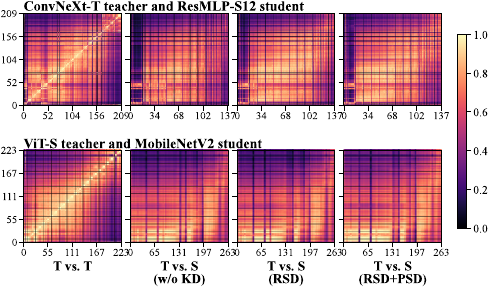}
\caption{\textbf{Cross-architectural feature similarities measured by CKA.}
Brighter colors indicate higher CKA similarity.}
\label{fig:cka_similarity}
\end{figure}

\paragraph{Representation effect.}
Figure~\ref{fig:cka_similarity} compares layerwise teacher--student CKA~\citep{kornblith2019similarity} under RSD.
Without KD, similarity is weak and fragmented; RSD strengthens it but remains diffuse.
In contrast, \method{} concentrates similarity into clearer regions, including a cleaner block for ConvNeXt-T to ResMLP-S12 and a more continuous band for ViT-S to MobileNetV2.
Because \method{} preserves the RSD objective and changes only gradient routing, this pattern is consistent with selective representation shaping rather than a uniform similarity increase.

\section{Conclusion}
\label{sec:conclusion}

We presented Parameter-Subset Distillation (PSD), a plug-in framework that routes teacher and label supervision to different student parameter subsets while preserving the host objective and inference graph.
Across datasets and distillation objectives, PSD consistently improves the host distillers without changing the deployed student or adding inference-time overhead.
These results support parameter-subset gradient routing as a simple, loss-agnostic optimization dimension for cross-architecture distillation.

\section*{Acknowledgments}
This work was supported by the Fundamental and Interdisciplinary Disciplines Breakthrough Plan of the Ministry of Education of China under Grant JYB2025XDXM504,
the New Generation Artificial Intelligence-National Science and Technology Major Project under Grant No.~2025ZD0124201,
and the National Natural Science Foundation of China under Grant No.~62676315.

\bibliography{references}

\clearpage
\input{appendix}
\end{document}

%% file: appendix.tex
\appendix
\setcounter{secnumdepth}{2}
\setcounter{equation}{0}
\setcounter{table}{0}
\setcounter{figure}{0}
\setcounter{algorithm}{0}
\setcounter{lemma}{0}
\renewcommand{\theequation}{S\arabic{equation}}
\renewcommand{\thetable}{S\arabic{table}}
\renewcommand{\thefigure}{S\arabic{figure}}
\renewcommand{\thealgorithm}{S\arabic{algorithm}}

\raggedbottom

\section*{Appendix}
The main paper presents the motivation, GSNR-guided parameter-subset construction, the two-subset projected update, and the main empirical results. This supplement provides the additional analyses and implementation details needed for verification and reproduction. Appendix~\ref{app:theory} gives the complete source--destination analysis, proves that gradient projection cannot be reproduced by scalar weighting, and defines the auxiliary gradient diagnostics used in the main paper. Appendix~\ref{app:implementation} specifies the one-time boundary calibration, the two-subset projected PSD update, objective-family instantiations, optimizer semantics, and default hyperparameters. Appendix~\ref{app:diagnostics} reports additional gradient diagnostics and training-cost measurements. Appendix~\ref{app:full_tables} reports the objective-level summary and all cross-architecture pair-level results.

\section{Formal Analysis of Destination-Conditioned Routing}
\label{app:theory}

\subsection{A general source--destination coefficient view}
\label{app:coefficient-view}
Let $q\in\{1,\ldots,Q\}$ index supervision sources and $r\in\{1,\ldots,R\}$ index destination parameter subsets. For source loss $\mathcal{L}^{q}$, define the gradient reaching subset $r$ as
\begin{equation}
    g_r^q = \nabla_{\theta_r}\mathcal{L}^{q}.
\end{equation}
A linear source--destination update can be written as
\begin{equation}
    \Delta\theta_r = -\eta\sum_{q=1}^{Q} A_{r,q} g_r^q,
\end{equation}
where $A\in\mathbb{R}^{R\times Q}$ records how strongly each source updates each destination.

\begin{theorem}[Scalar weighting is source--destination separable]
Within the linear update model above, suppose an optimizer uses source-wise scalar loss weights $\lambda_q$ and destination-wise learning-rate multipliers $\mu_r$. Then its coefficient matrix is $A=\bm{\mu}\bm{\lambda}^{\top}$ and therefore $\operatorname{rank}(A)\leq 1$.
\end{theorem}
\begin{proof}
The update on subset $r$ is
\begin{equation}
\Delta\theta_r=-\eta\mu_r\sum_{q=1}^{Q}\lambda_q g_r^q.
\end{equation}
Hence $A_{r,q}=\mu_r\lambda_q$, which is the outer product $\bm{\mu}\bm{\lambda}^{\top}$. Row scaling can change the total update magnitude of a destination subset, but the ratio between any two sources is identical in every row.
\end{proof}

For PSD, the two sources are distillation and supervision and the two destinations are the front and back subsets. For an internal selected boundary $0<s^\star<M$, the balanced routing preference gives
\begin{equation}
A_{\mathrm{PSD}}=
\begin{bmatrix}
1+\alpha & 1-\alpha\\
1-\alpha & 1+\alpha
\end{bmatrix},
\qquad
\det(A_{\mathrm{PSD}})=4\alpha.
\end{equation}
Thus $\operatorname{rank}(A_{\mathrm{PSD}})=2$ for every $0<\alpha<1$. All routing coefficients are positive, the front row is teacher-heavy, and the back row is task-heavy:
\begin{equation}
\frac{A_{f,\mathrm{dist}}}{A_{f,\mathrm{sup}}}=\frac{1+\alpha}{1-\alpha}>1,
\qquad
\frac{A_{b,\mathrm{dist}}}{A_{b,\mathrm{sup}}}=\frac{1-\alpha}{1+\alpha}<1.
\end{equation}
At the same time, both rows have the same total coefficient budget:
\begin{equation}
 A_{f,\mathrm{dist}}+A_{f,\mathrm{sup}}
 =A_{b,\mathrm{dist}}+A_{b,\mathrm{sup}}=2.
\end{equation}
The two subsets therefore differ in source composition, while the coefficients in each row still sum to 2. This opposite preference cannot be produced by source-wise scalar weights. At the endpoint controls $s^\star=0$ and $s^\star=M$, only the back or front destination is active, respectively; the rank-two result therefore applies only to internal boundaries.

\subsection{Gradient projection is not scalar reweighting}
\label{app:projection}
Let $\Pf\nabla_{\theta}\mathcal{L}=(\nabla_{\theta_f}\mathcal{L},0)$ and $\Pb\nabla_{\theta}\mathcal{L}=(0,\nabla_{\theta_b}\mathcal{L})$.

\begin{lemma}[A scalar cannot implement a non-degenerate destination mask]
If $\nabla_{\theta_f}\mathcal{L}\neq0$ and $\nabla_{\theta_b}\mathcal{L}\neq0$, no scalar $w$ satisfies $w\nabla_{\theta}\mathcal{L}=\Pf\nabla_{\theta}\mathcal{L}$ or $w\nabla_{\theta}\mathcal{L}=\Pb\nabla_{\theta}\mathcal{L}$.
\end{lemma}
\begin{proof}
For the front-only case, matching the front component requires $w=1$, while matching the back component then requires $\nabla_{\theta_b}\mathcal{L}=0$, a contradiction. The back-only case is symmetric. Scalar weighting succeeds only in the degenerate case where the removed gradient is already zero.
\end{proof}

This result clarifies the role of the training graph. Freezing the back parameters on the front path and detaching the split representation on the back path are not merely alternative implementations of scalar loss weighting; they change which student parameters each source can update.

\subsection{Why a larger GSNR receives a larger coefficient}
\label{app:gsnr-ordering}
At a fixed checkpoint, let $G_j^q$ be the stochastic mini-batch gradient of source $q\in\{\mathrm{dist},\mathrm{sup}\}$ on parameter group $\theta_j$. Define
\[
\mu_j^q=\mathbb{E}[G_j^q],\qquad
(\sigma_j^q)^2=
\mathbb{E}\lVert G_j^q-\mu_j^q\rVert_2^2,
\]
and
\[
r_j^q=
\frac{\lVert\mu_j^q\rVert_2^2}{(\sigma_j^q)^2}.
\]

\paragraph{Proposition.}
The scalar coefficient minimizing the expected squared distance between the scaled stochastic gradient and its source-specific expected gradient is
\[
c_{j,q}^\star
=
\operatorname*{arg\,min}_{c}
\mathbb{E}\lVert cG_j^q-\mu_j^q\rVert_2^2
=
\frac{r_j^q}{1+r_j^q}.
\]
Consequently,
\[
r_j^{q_1}>r_j^{q_2}
\quad\Longrightarrow\quad
c_{j,q_1}^\star>c_{j,q_2}^\star.
\]

\paragraph{Proof.}
Writing $G=\mu+\xi$, with $\mathbb{E}[\xi]=0$ and $\mathbb{E}\lVert\xi\rVert_2^2=\sigma^2$, gives
\[
\mathbb{E}\lVert cG-\mu\rVert_2^2
=
(c-1)^2\lVert\mu\rVert_2^2+c^2\sigma^2.
\]
Differentiating with respect to $c$ yields
\[
c^\star
=
\frac{\lVert\mu\rVert_2^2}
{\lVert\mu\rVert_2^2+\sigma^2}
=
\frac{r}{1+r}.
\]
Since
\[
\frac{\partial c^\star}{\partial r}
=
\frac{1}{(1+r)^2}>0,
\]
the optimal reliability coefficient is strictly increasing in GSNR.
\hfill\(\square\)

For the two sources, define
\[
\kappa_j^q=\frac{r_j^q}{1+r_j^q}.
\]
A budget-preserving conversion of these reliability scores is
\[
\widetilde{\lambda}_j^{\mathrm{dist}}
=
\frac{2\kappa_j^{\mathrm{dist}}}
{\kappa_j^{\mathrm{dist}}+\kappa_j^{\mathrm{sup}}},
\qquad
\widetilde{\lambda}_j^{\mathrm{sup}}
=
\frac{2\kappa_j^{\mathrm{sup}}}
{\kappa_j^{\mathrm{dist}}+\kappa_j^{\mathrm{sup}}}.
\]
Equivalently,
\[
\widetilde{\lambda}_j^{\mathrm{dist}}=1+\delta_j,
\qquad
\widetilde{\lambda}_j^{\mathrm{sup}}=1-\delta_j,
\]
where
\[
\delta_j=
\frac{
\kappa_j^{\mathrm{dist}}-
\kappa_j^{\mathrm{sup}}
}{
\kappa_j^{\mathrm{dist}}+
\kappa_j^{\mathrm{sup}}
}.
\]
Because $r/(1+r)$ is strictly increasing,
\[
\operatorname{sign}(\delta_j)
=
\operatorname{sign}
\left(r_j^{\mathrm{dist}}-r_j^{\mathrm{sup}}\right)
=
\operatorname{sign}(\Gamma_j).
\]
Hence, a larger GSNR induces a larger coefficient under this budget-preserving reliability map.

PSD uses this result only to determine coefficient ordering. Since Eq.~\eqref{eq:supp-gsnr} is a finite-calibration estimate, PSD replaces the data-dependent magnitude $\lvert\delta_j\rvert$ with the fixed contrast $\alpha$. Therefore, GSNR determines which source receives the larger coefficient, while $\alpha$ determines the bounded strength of the preference.

\subsection{Definitions of the auxiliary gradient diagnostics}
Following the parameter-wise gradient signal-to-noise ratio (GSNR) of \citet{liu2020gsnr}, we adapt the statistic to vector-valued gradients aggregated over the ordered parameter groups defined in Appendix~\ref{app:implementation}.
Let $r\in\{f,b\}$ denote one of the final parameter subsets induced by the automatically selected boundary $s^\star$, and let $g_{r,k}^{q}$ be the gradient of source $q\in\{\mathrm{dist},\mathrm{sup}\}$ on mini-batch $k$. In addition to the subset-wise GSNR defined in Appendix~\ref{app:implementation}, the diagnostics report the distillation-gradient norm share
\begin{equation}
\nu_r
=\frac{1}{K}\sum_{k=1}^{K}
\frac{\lVert g_{r,k}^{\mathrm{dist}}\rVert_2}
{\lVert g_{r,k}^{\mathrm{dist}}\rVert_2+\lVert g_{r,k}^{\mathrm{sup}}\rVert_2+\varepsilon_{\mathrm{num}}}
\end{equation}
and the supervised--distillation gradient cosine
\begin{equation}
c_r
=\frac{1}{K}\sum_{k=1}^{K}
\frac{\langle g_{r,k}^{\mathrm{sup}},g_{r,k}^{\mathrm{dist}}\rangle}
{\lVert g_{r,k}^{\mathrm{sup}}\rVert_2\lVert g_{r,k}^{\mathrm{dist}}\rVert_2+\varepsilon_{\mathrm{num}}}.
\end{equation}
Here $\varepsilon_{\mathrm{num}}>0$ is used only to avoid division by zero. The norm share characterizes relative source magnitude, whereas the cosine characterizes directional compatibility. Neither quantity is combined with GSNR in the automatic boundary selector.

\section{Implementation and Reproducibility}
\label{app:implementation}

\subsection{Automatic parameter-subset construction}
The deployable student parameters are organized into $M$ ordered, disjoint groups along forward depth,
\begin{equation}
\theta=\bigcup_{j=1}^{M}\theta_j,
\qquad
\theta_i\cap\theta_j=\varnothing\quad(i\neq j).
\end{equation}
Hierarchical students use natural stage transitions, while isotropic students use contiguous groups of consecutive blocks. In all experiments, $M=4$ and the candidate split-index set is $\mathcal{I}=\{0,1,2,3,4\}$, including both endpoints. A candidate $s\in\mathcal{I}$ defines
\begin{equation}
\theta_{\leq s}=\bigcup_{j=1}^{s}\theta_j,
\qquad
\theta_{>s}=\bigcup_{j=s+1}^{M}\theta_j,
\end{equation}
with the empty-union convention at the endpoints.

The student is first optimized for $E_w$ epochs with the original baseline objective. At the resulting checkpoint, the model state is held fixed while source-specific gradients are collected from $K$ training mini-batches without parameter updates:
\begin{equation}
g_{j,k}^{q}=\nabla_{\theta_j}\mathcal{L}^{q}(\mathcal{B}_k),
\qquad q\in\{\mathrm{dist},\mathrm{sup}\}.
\end{equation}
For each group and source, PSD computes
\begin{equation}
\begin{aligned}
\bar g_j^q&=\frac{1}{K}\sum_{k=1}^{K}g_{j,k}^{q},\\
 u_j^q&=\frac{1}{K}\sum_{k=1}^{K}\lVert g_{j,k}^{q}\rVert_2^2,\\
 v_j^q&=\frac{1}{K}\sum_{k=1}^{K}\lVert g_{j,k}^{q}-\bar g_j^q\rVert_2^2,\\
\mathrm{GSNR}_{j}^{q}
&=\begin{cases}
0, & u_j^q=0,\\[1mm]
\displaystyle\frac{\lVert\bar g_j^q\rVert_2^2}
{v_j^q+\epsilon_{\mathrm{rel}}u_j^q}, & u_j^q>0.
\end{cases}
\end{aligned}
\label{eq:supp-gsnr}
\end{equation}
The zero branch covers sources that are unreachable from a parameter group. For reachable sources, the relative stabilizer $\epsilon_{\mathrm{rel}}>0$ makes the ratio invariant to positive rescaling of either source loss. The local stability gap uses a separate log floor $\epsilon_{\log}>0$:
\begin{equation}
\Gamma_j
=\log(\mathrm{GSNR}_{j}^{\mathrm{dist}}+\epsilon_{\log})
-\log(\mathrm{GSNR}_{j}^{\mathrm{sup}}+\epsilon_{\log}).
\end{equation}
For each candidate boundary, the mismatch regret is
\begin{equation}
\mathcal{R}(s)
=\sum_{j=1}^{s}[-\Gamma_j]_+
+\sum_{j=s+1}^{M}[\Gamma_j]_+,
\qquad [a]_+=\max(a,0).
\end{equation}
PSD selects the minimum-regret boundary using an $\mathcal{O}(M)$ prefix scan:
\begin{equation}
s^\star
=\operatorname*{arg\,min}_{s\in\mathcal{I}}\mathcal{R}(s)
=\operatorname*{arg\,max}_{s\in\mathcal{I}}\sum_{j=1}^{s}\Gamma_j.
\label{eq:supp-boundary}
\end{equation}
The selected subsets $\theta_f=\theta_{\leq s^\star}$ and $\theta_b=\theta_{>s^\star}$ remain fixed for the rest of training. The empty prefix has score zero, so an all-negative stability-gap profile selects $s^\star=0$, while an all-positive profile selects $s^\star=M=4$. Boundary construction uses training batches only; it neither uses validation accuracy nor requires separate training for every candidate split.

\subsection{PSD as a wrapper around an existing distiller}
Let the student be $S=B\circ F$, with split representation $h=F(x;\theta_f)$ and output $z=B(h;\theta_b)$. For baseline distiller $m$, PSD keeps the internal definition of $\mathcal{L}^{(m)}_{\mathrm{dist}}$ unchanged and composes it with the two projected losses
\begin{align}
\mathcal{L}_f
&=(1+\alpha)\mathcal{L}^{(m)}_{\mathrm{dist},f}
+(1-\alpha)\mathcal{L}_{\mathrm{sup},f},\\
\mathcal{L}_b
&=(1-\alpha)\mathcal{L}^{(m)}_{\mathrm{dist},b}
+(1+\alpha)\mathcal{L}_{\mathrm{sup},b},\\
g_{\mathrm{PSD}}
&=\Pf\nabla_{\theta}\mathcal{L}_f
+\Pb\nabla_{\theta}\mathcal{L}_b.
\end{align}
Here $\Pf g=(g_{\theta_f},0)$ and $\Pb g=(0,g_{\theta_b})$. At $s^\star=0$, the front projection vanishes and the back row acts on the whole student; at $s^\star=M$, the back projection vanishes and the front row acts globally. Algorithm~\ref{alg:psd} specifies the one-time calibration and subsequent routed updates.

\begin{algorithm}[t]
\caption{PSD with automatic boundary calibration}
\label{alg:psd}
\begin{algorithmic}[1]
\Require frozen teacher $T$, student $S$, baseline distiller $m$, ordered groups $\{\theta_j\}_{j=1}^{M}$, candidate split indices $\mathcal{I}$, $E_w$, $K$, $\epsilon_{\mathrm{rel}}$, $\epsilon_{\log}$, $\alpha$
\State Train $S$ for $E_w$ epochs with the original baseline objective
\State Hold the model state fixed and collect $g_{j,k}^{q}$ for both sources over $K$ training mini-batches
\State Compute Eq.~\eqref{eq:supp-gsnr} and select $s^\star$ by Eq.~\eqref{eq:supp-boundary}
\State Fix $(\theta_f,\theta_b)$ for the remaining training schedule
\For{each subsequent mini-batch $(x,y)$}
    \State Compute and cache all teacher responses required by $m$
    \If{$\theta_f\neq\varnothing$}
        \State Compute $h=F(x;\theta_f)$ and $z_f=B(h;\theta_b)$
        \State Construct $\mathcal{L}_f$; retain $g_f=\nabla_{\theta_f}\mathcal{L}_f$ and discard its $\theta_b$ components
    \EndIf
    \If{$\theta_b\neq\varnothing$}
        \State Reuse $h$ with stop-gradient, or use $x$ when $\theta_f=\varnothing$, and evaluate the back path
        \State Construct $\mathcal{L}_b$; retain $g_b=\nabla_{\theta_b}\mathcal{L}_b$
    \EndIf
    \State Accumulate the active projected gradients and the baseline-defined auxiliary gradients
    \State Perform one optimizer step
\EndFor
\end{algorithmic}
\end{algorithm}

\subsection{Responses before and after the split}
Suppose a feature- or layer-wise baseline uses
\begin{equation}
\mathcal{L}^{(m)}_{\mathrm{dist}}=\sum_{j\in\mathcal{J}}\ell_j(r_j^S,r_j^T).
\end{equation}
For a response before the split, $r_j^S$ depends only on $\theta_f$, so $\nabla_{\theta_b}\ell_j=0$. We include the term on the front path and omit it from the back-path loss to avoid an evaluation whose routed back gradient is identically zero. For a response after the split, the same analytical term is evaluated twice: through $B(F(x))$ on the front path, with the resulting deployed-student gradient projected to $\theta_f$, and through $B(\sg(F(x)))$ on the back path, which updates only $\theta_b$.

\subsection{Objective-family instantiations}
Table~\ref{tab:instantiations} summarizes how the general rule applies to the evaluated objectives. The evaluated families include KD~\citep{hinton2015distilling}, DKD~\citep{zhao2022decoupled}, DIST~\citep{huang2022knowledge}, FitNets~\citep{romero2015fitnets}, OFA~\citep{hao2023one}, CC~\citep{peng2019correlation}, RKD~\citep{park2019relational}, CRD~\citep{tian2020contrastive}, and RSD~\citep{zhang2025cross}. Baseline-specific temperatures, target/non-target decompositions, projectors, relation encoders, negatives, and memory-bank operations remain unchanged.

\begin{table*}[t]
\centering
\caption{PSD instantiation by objective family. ``Student gradient'' refers only to the deployed student parameters; auxiliary baseline parameters are handled as described in the text.}
\label{tab:instantiations}
\footnotesize
\setlength{\tabcolsep}{2.5pt}
\renewcommand{\arraystretch}{1.12}
\begin{tabularx}{\textwidth}{p{2.0cm}p{2.4cm}X X}
\toprule
Family & Examples & Front path & Back path \\
\midrule
Logit & KD, DKD, DIST & Evaluate the original logit objective on $z=B(F(x))$ and retain the deployed-student gradient only on $\theta_f$. & Recompute $z_b=B(\sg(F(x)))$ and evaluate the same objective; the stop-gradient operation prevents gradients from reaching $\theta_f$. \\
Feature / exit & FitNets, OFA & Pre-split terms are evaluated only on the front path. Post-split terms use the current back network as a differentiable readout, while its parameter gradient is discarded. & Pre-split terms are omitted. Post-split terms are recomputed from the detached split representation and update $\theta_b$. \\
Relation / contrastive & CC, RKD, CRD & Construct the baseline relation, graph, or contrastive loss from path-specific student responses and cached teacher responses; route the deployed-student gradient to $\theta_f$. & Reconstruct path-dependent relations from responses generated by $B(\sg(F(x)))$; route the deployed-student gradient to $\theta_b$. \\
CAKD-specific & RSD & Evaluate the original invariance-maximization and feature-decorrelation objective on the path-specific penultimate embedding; route the deployed-student gradient to $\theta_f$. & Recompute the penultimate embedding from $B(\sg(F(x)))$ and apply the unchanged RSD objective; update only $\theta_b$. \\
Multi-layer / attention & Layer-wise feature or attention KD & Apply the pre-/post-split rule independently to each term. & Apply the pre-/post-split rule independently to each term. \\
\bottomrule
\end{tabularx}
\end{table*}

\subsection{Auxiliary parameters, stateful layers, and repeated forwards}
Let $\phi^{(m)}$ denote projectors, adapters, auxiliary classifiers, contrastive heads, or relation encoders introduced by the baseline. PSD routes only the deployed student parameters $(\theta_f,\theta_b)$. The definition and update rule of $\phi^{(m)}$ follow the original baseline. Using two projected student evaluations does not introduce extra optimizer steps or duplicate state updates. Modules discarded by the baseline after training remain discarded under PSD.

The front path must not evaluate $B$ under \texttt{no\_grad}, because doing so would remove the output-to-representation Jacobian and block the intended gradient to $\theta_f$. Instead, the graph through $B$ is retained while parameter-gradient components on $\theta_b$ from that path are discarded. The back evaluation uses $\sg(h)$, which preserves the current representation value while preventing its gradient from reaching $\theta_f$.

BatchNorm affine parameters follow the subset containing the layer, while running statistics are advanced once per mini-batch on one canonical student forward. For an internal boundary this is the ordinary $B(F(x))$ evaluation; running-statistic changes from the detached recomputation are suppressed or restored. At $s^\star=0$, the all-back evaluation is the canonical forward. LayerNorm has no running statistics and its affine parameters follow the same subset rule.

Teacher responses are computed once under \texttt{no\_grad} and cached. The back output is recomputed from $B(\sg(h))$ because its gradient boundary differs. Memory banks or queues are advanced once per mini-batch, not once per projected evaluation. All routed gradients are accumulated before a single optimizer step; separate path-wise optimizer steps would alter momentum or AdamW state and would no longer isolate parameter-subset routing.

\subsection{Architecture-Specific Grouping and Boundary-Selection Protocol}
\label{sec:grouping_selection}

\paragraph{Architecture-specific parameter grouping.}
We partition every deployable student into exactly $M=4$ ordered and disjoint parameter groups, which yields the common candidate split-index set
\begin{equation}
\mathcal{I}=\{0,1,2,3,4\}.
\end{equation}
The endpoint $s=0$ assigns the entire student to the back subset, and $s=M=4$ assigns it to the front subset. Using the same number of groups yields a common boundary-index set across architectures while preserving architecture-specific module semantics. Each internal boundary is placed only between complete computational modules; PSD never splits a residual block, inverted-residual block, Transformer block, MLP block, or Swin stage internally.

The input stem or patch-embedding module belongs to $\theta_1$. Learned class tokens, distillation tokens, mask tokens, and positional embeddings also belong to $\theta_1$. For hierarchical architectures, a stride-changing convolution, downsampling block, or patch-merging module is assigned to the later group that receives its output. The terminal normalization layer, global pooling operator, and classification head belong to $\theta_4$. BatchNorm, LayerNorm, and GroupNorm affine parameters follow the group of their parent module. BatchNorm running means and variances are buffers and are therefore not included in the parameter groups. Training-only projectors, adapters, auxiliary classifiers, relation encoders, contrastive heads, queues, and memory banks are excluded from the boundary statistics and retain the update rule of the original distillation baseline.

Table~\ref{tab:architecture_grouping} provides the complete grouping used in all experiments. The notation B1--B3 denotes Blocks 1--3, and channel numbers denote the output channels of the corresponding MobileNet stage.

\begin{table*}[t]
\centering
\caption{Architecture-specific parameter grouping and warm-up settings. Every student is decomposed into $M=4$ ordered and disjoint parameter groups and uses the common candidate split-index set $\mathcal{I}=\{0,1,2,3,4\}$, including both endpoints. The endpoint $s=0$ assigns the full student to the back subset, whereas $s=M=4$ assigns it to the front subset. Transition or downsampling modules are assigned to the later group. Final normalization, pooling, and classification heads belong to $\theta_4$. All configurations use $K=32$ calibration mini-batches.}
\label{tab:architecture_grouping}
\small
\setlength{\tabcolsep}{5pt}
\begin{tabularx}{\textwidth}{l X c c}
\toprule
Student & Ordered parameter groups $(\theta_1;\theta_2;\theta_3;\theta_4)$
& CIFAR-100 $E_w$ & ImageNet-1K $E_w$ \\
\midrule
ResNet18
& stem + layer1; layer2; layer3; layer4
& 30 & 10 \\
MobileNetV1
& stem + 64- and 128-channel blocks; 256-channel blocks; 512-channel blocks; 1024-channel blocks
& 30 & 10 \\
MobileNetV2
& stem + 16-, 24-, and 32-channel stages; 64-channel stage; 96- and 160-channel stages; 320-channel stage + final $1{\times}1$ convolution
& 30 & 10 \\
DeiT-T
& patch embedding, tokens, positional embeddings, and B1--B3; B4--B6; B7--B10; B11--B12
& 30 & 30 \\
Swin-P / Swin-N
& patch embedding + Stage 1; Stage 2; Stage 3; Stage 4
& 30 & 30 \\
ResMLP-S12
& patch embedding + B1--B3; B4--B6; B7--B10; B11--B12
& 30 & 30 \\
\bottomrule
\end{tabularx}
\end{table*}

\paragraph{Warm-up checkpoint.}
Boundary selection is performed once after the first $10\%$ of the original training schedule. Specifically, we use $E_w=30$ for every 300-epoch run and $E_w=10$ for every 100-epoch run. The warm-up epochs are part of the original training budget rather than additional epochs. During warm-up, the student is optimized using the unmodified baseline objective
\begin{equation}
\mathcal{L}_{\mathrm{base}}
=
\mathcal{L}_{\mathrm{sup}}
+
\mathcal{L}_{\mathrm{dist}}^{(m)}.
\end{equation}
No routed gradients, subset-specific coefficients, or validation-set information are used before the warm-up checkpoint.

\paragraph{Calibration data.}
At the warm-up checkpoint, we sample $K=32$ non-overlapping global mini-batches from the training set without replacement. Each mini-batch is processed using the original stochastic training preprocessing of the corresponding baseline, including random cropping, horizontal flipping, Mixup, CutMix, RandAugment or AutoAugment, color jitter, and random erasing whenever they are part of the training recipe. The realized augmented mini-batch is shared by the supervised and distillation source-gradient evaluations.

\paragraph{Calibration model state.}
The frozen teacher remains in evaluation mode and is evaluated under \texttt{no\_grad}. The student remains in training mode with gradients enabled, but no optimizer or scheduler step is taken, so its parameter values remain fixed during calibration. Dropout and stochastic depth follow the original training configuration. BatchNorm uses mini-batch statistics, but its running buffers are restored after each calibration mini-batch so that all source gradients are measured at the same parameter values and buffer state. Queues, memory banks, and exponential-moving-average states are not advanced during calibration.

All source-specific gradients are computed in FP32. Automatic mixed precision, dynamic loss scaling, gradient clipping, weight decay, momentum updates, and optimizer-side regularization are excluded from the gradient statistics. Consequently, $g_{j,k}^{q}$ contains only the gradient induced by source loss $\mathcal{L}^{q}$ on the deployable student parameters.

\paragraph{Source-specific gradient collection.}
For every calibration mini-batch $\mathcal{B}_k$, we compute the supervised and distillation gradients separately:
\begin{equation}
g_{j,k}^{\mathrm{sup}}
=
\nabla_{\theta_j}\mathcal{L}_{\mathrm{sup}}(\mathcal{B}_k),
\qquad
g_{j,k}^{\mathrm{dist}}
=
\nabla_{\theta_j}\mathcal{L}_{\mathrm{dist}}^{(m)}(\mathcal{B}_k).
\end{equation}
Both gradients are evaluated at the same student checkpoint, on the same realized augmented mini-batch, and from the same student forward graph. Augmentation, Dropout, and stochastic-depth masks are therefore not resampled between the supervised and distillation gradient evaluations. For objectives containing multiple distillation terms, $\mathcal{L}_{\mathrm{dist}}^{(m)}$ denotes the complete original teacher-driven objective, including its baseline-specific internal coefficients and temperatures.

In distributed training, the local gradient of every deployable student parameter is averaged across all participating ranks before the group gradient $g_{j,k}^{q}$ is constructed. Therefore, $K=32$ counts global mini-batches rather than per-device micro-batches. All ranks use the same boundary after the selected index is broadcast from rank zero.

We use $\epsilon_{\mathrm{rel}}=10^{-12}$ for the relative GSNR stabilizer and $\epsilon_{\log}=10^{-12}$ for the stability-gap log floor. The two constants have distinct roles even though they use the same numerical value. The calibration gradients are accumulated only for statistical estimation and are cleared after each source evaluation. No optimizer step or learning-rate-scheduler step is performed during calibration.

\paragraph{Deterministic tie breaking.}
Let
\begin{equation}
\mathcal{R}_{\min}=\min_{s\in\mathcal{I}}\mathcal{R}(s)
\end{equation}
and define the numerically tied candidate set as
\begin{equation}
\mathcal{I}_{\mathrm{tie}}
=
\left\{
s\in\mathcal{I}
:
\mathcal{R}(s)\leq \mathcal{R}_{\min}+10^{-8}
\right\}.
\end{equation}
If $\mathcal{I}_{\mathrm{tie}}$ contains more than one boundary, we select the candidate closest to the architectural midpoint $M/2$. If two candidates are equally distant from the midpoint, we select the earlier boundary. Equivalently, the final decision uses the lexicographic rule
\begin{equation}
s^\star
=
\underset{s\in\mathcal{I}_{\mathrm{tie}}}{\operatorname{arg\,min}}
\left(
\left|s-\frac{M}{2}\right|,
s
\right).
\end{equation}
This deterministic rule prevents numerical ties from producing implementation- or hardware-dependent selections.

\paragraph{Endpoint participation and recorded selections.}
For each teacher--student--objective configuration, the selector computes $\mathcal{R}(s)$ for all five candidate indices $s\in\mathcal{I}=\{0,1,2,3,4\}$ from source-specific group-wise GSNR values measured at a single calibration checkpoint. It neither trains the five candidate splits separately nor evaluates their predictive accuracies. Both endpoints participate in this automatic score-based selection rather than serving as post-hoc controls. At $s=0$, $\theta_f=\varnothing$ and the back row acts on the whole student. At $s=4=M$, $\theta_b=\varnothing$ and the front row acts on the whole student.

\begin{center}
\footnotesize
\setlength{\tabcolsep}{2.5pt}
\renewcommand{\arraystretch}{0.90}
\begin{tabularx}{\columnwidth}{>{\raggedright\arraybackslash}p{0.42\columnwidth}>{\raggedright\arraybackslash}p{0.31\columnwidth}>{\centering\arraybackslash}X}
\toprule
Experimental family & Physical split & Final $s^\star$ \\
\midrule
Non-CNN teacher $\to$ ResNet18 & after layer2 & 2 \\
Non-CNN teacher $\to$ MobileNetV2 & after 64-channel stage & 2 \\
CNN teacher $\to$ DeiT-T & after B6 & 2 \\
Mixer $\to$ DeiT-T & after B6 & 2 \\
CNN teacher $\to$ Swin & after Stage 3 & 3 \\
Mixer $\to$ Swin & after Stage 2 & 2 \\
CNN/Swin teacher $\to$ ResMLP & after B10 & 3 \\
Same-paradigm CNN $\to$ ResNet18 & after layer3 & 3 \\
ResNet50 $\to$ MobileNetV1 & after 512-channel stage & 3 \\
\bottomrule
\end{tabularx}
\end{center}

In particular, the three configurations used for the gradient diagnostics are Swin-T $\to$ ResNet18 with $s^\star=2$, Mixer-B/16 $\to$ DeiT-T with $s^\star=2$, and ConvNeXt-T $\to$ ResMLP-S12 with $s^\star=3$.

\paragraph{Continuation after boundary selection.}
Before calibration, we save the optimizer state, learning-rate-scheduler state, automatic-mixed-precision scaler state, exponential-moving-average state, data-loader state, CPU/GPU random-number-generator states, student and auxiliary-module modes, and mutable model buffers. These states are restored immediately after the boundary has been selected. Training then resumes from the same warm-up checkpoint without rewinding or reinitializing any state. The selected boundary remains fixed for all subsequent epochs, and the warm-up and calibration procedures are not repeated.

The effective routed coefficients used after boundary selection are
\begin{equation}
(\lambda_f^{\mathrm{dist}},\lambda_f^{\mathrm{sup}})
=
(1.2,0.8),
\qquad
(\lambda_b^{\mathrm{dist}},\lambda_b^{\mathrm{sup}})
=
(0.8,1.2).
\end{equation}
These values correspond to $\alpha=0.2$ under the balanced parameterization $(1+\alpha,1-\alpha)$ and $(1-\alpha,1+\alpha)$ used in the main paper. The coefficients for each subset therefore sum to $2$. The resulting distillation-to-supervision ratios are $r_f=1.50$ and $r_b\approx0.67$. No additional global task-only path is included in the reported algorithm or experiments. All routed gradients are accumulated before one optimizer step.

During ordinary PSD training, BatchNorm running statistics are updated exactly once per mini-batch by the canonical front-path forward. Running-statistic updates are disabled during the detached back-path recomputation. The selected grouping and boundary affect only training-time gradient allocation and introduce no change to the deployed student architecture.

\begin{table}[!htbp]
\centering
\caption{Unified boundary-selection, routing, and compute-environment settings used in all experiments.}
\label{tab:unified_selection_settings}
\footnotesize
\setlength{\tabcolsep}{3pt}
\begin{tabularx}{\columnwidth}{>{\raggedright\arraybackslash}p{0.48\columnwidth}>{\raggedright\arraybackslash}X}
\toprule
Setting & Value \\
\midrule
Number of ordered groups $M$ & 4 \\
Valid boundaries $\mathcal{I}$ & $\{0,1,2,3,4\}$ \\
Warm-up fraction & $10\%$ of training schedule \\
CIFAR-100 warm-up epochs & 30 \\
ImageNet-1K CNN warm-up epochs & 10 \\
ImageNet-1K Transformer/MLP warm-up epochs & 30 \\
Calibration mini-batches $K$ & 32 calibration mini-batches \\
Calibration data source & Training set only \\
Calibration sampling & Without replacement \\
Calibration student mode & Training mode with gradients enabled \\
Calibration teacher mode & Evaluation mode under \texttt{no\_grad} \\
Calibration precision & FP32 \\
Calibration augmentation & Original stochastic training preprocessing \\
BatchNorm running-statistic update & Temporarily active; buffers restored after each calibration mini-batch \\
Dropout during calibration & Enabled when present \\
Stochastic depth during calibration & Enabled when present \\
Distributed gradient & All-rank averaged global-batch gradient \\
GSNR relative stabilizer $\epsilon_{\mathrm{rel}}$ & $10^{-12}$ \\
Stability-gap log floor $\epsilon_{\log}$ & $10^{-12}$ \\
Numerical tie tolerance & $10^{-8}$ \\
Tie-breaking rule & Closest to $M/2=2$, then earlier boundary \\
Optimizer update during calibration & None \\
Scheduler update during calibration & None \\
Optimizer state after calibration & Preserved \\
Scheduler state after calibration & Preserved \\
Selected boundary after calibration & Fixed for the remaining epochs \\
Front coefficients & $(1.2,0.8)$ \\
Back coefficients & $(0.8,1.2)$ \\
Coefficient budget per subset & 2 \\
Derived routing ratios $(r_f,r_b)$ & $(1.50,0.67)$ \\
Optimizer steps per mini-batch & 1 \\
Inference overhead & 0 \\
Compute-node GPUs & $8\times$ NVIDIA A800 80\,GB PCIe \\
Compute-node CPUs & $2\times$ Intel Xeon Platinum 8352Y at 2.20\,GHz; 32 physical cores per CPU and 128 logical CPUs in total \\
Host operating system & Ubuntu 22.04 LTS; Linux 5.15.0-177-generic; x86-64 \\
NVIDIA driver / reported CUDA compatibility & 595.45.04 / 13.2 (\texttt{nvidia-smi}) \\
\bottomrule
\end{tabularx}
\end{table}

\section{Additional Diagnostic Protocols}
\label{app:diagnostics}

\subsection{Gradient diagnostics}
\label{app:diagnostic-trajectories}
\begin{figure}[t]
\centering
\includegraphics[width=\columnwidth]{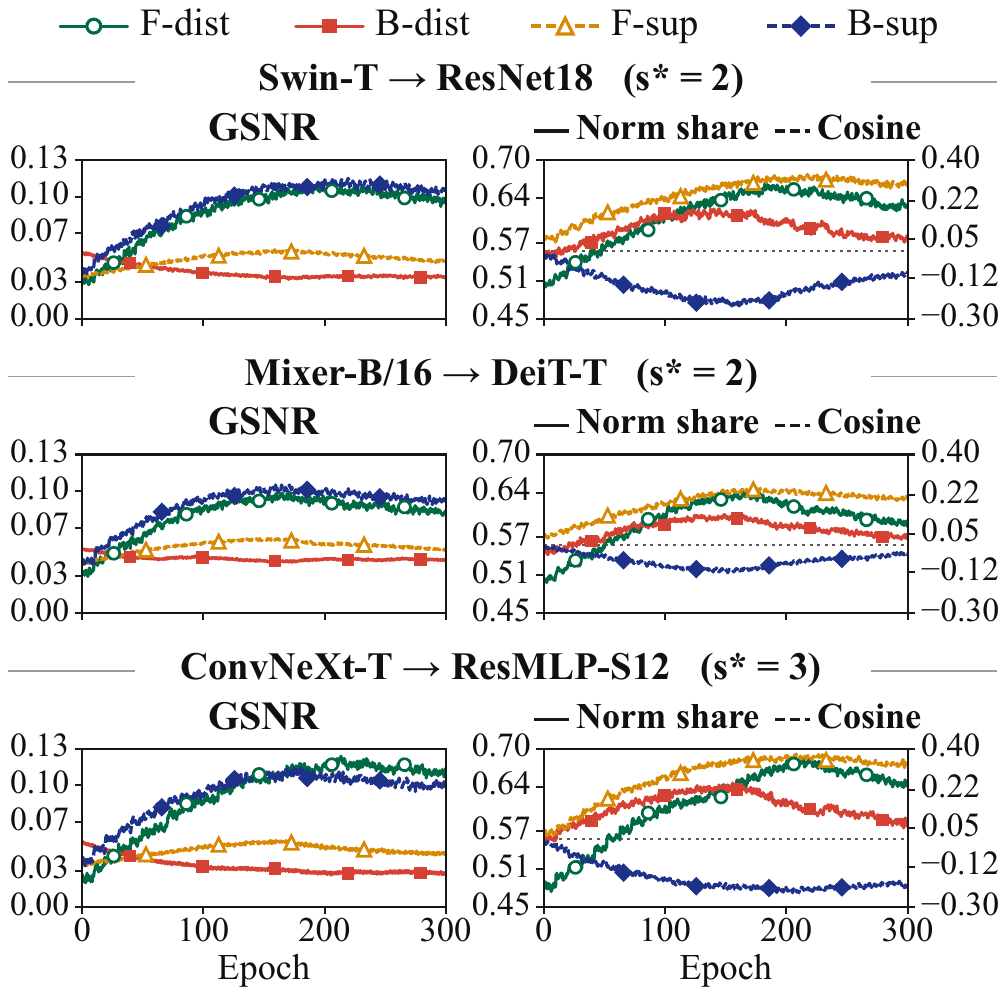}
\caption{
Full gradient-diagnostic trajectories at the automatically selected boundaries.
Rows show Swin-T $\rightarrow$ ResNet18 with $s^\star=2$, Mixer-B/16 $\rightarrow$ DeiT-T with $s^\star=2$, and ConvNeXt-T $\rightarrow$ ResMLP-S12 with $s^\star=3$.
The left column reports subset-wise GSNR; the right column reports the distillation-gradient norm share and supervised--distillation gradient cosine.
F and B denote the final front and back subsets induced by each selected boundary.
}
\label{fig:supp-gradient-diagnostics-three}
\end{figure}

Figure~\ref{fig:grad_diagnostics} shows diagnostics for Swin-T $\rightarrow$ ResNet18. Figure~\ref{fig:supp-gradient-diagnostics-three} reports the full trajectories for three cross-architecture configurations. They use the same source losses, ordered parameter groups, and relative GSNR stabilizer as the selector. In every configuration, the reported front--back subsets are induced by the final automatically selected $s^\star$. In row order, the selected boundaries are $s^\star=[2,2,3]$.

\subsection{Cost reporting}
\label{app:cost}
Table~\ref{tab:cost} reports the measured training cost. The deployed student is unchanged, so inference parameters, FLOPs, and latency are identical to those of the original student. In the measured Swin-T $\to$ ResNet18 RSD setup, PSD increases full-run wall-clock time from 22,293s to 25,012s, or $1.12\times$ relative to RSD. The extra memory and time are confined to routed-path evaluation, the one-time $K$-batch calibration, and gradient accumulation.

\begin{center}
\begin{minipage}{\columnwidth}
\captionof{table}{Training cost for Swin-T $\to$ ResNet18 with RSD on CIFAR-100. Timing uses batch size 128 and $224\times224$ inputs.}
\label{tab:training_cost}
\label{tab:cost}
\small
\setlength{\tabcolsep}{2.5pt}
\begin{tabular}{lrrrr}
\toprule
Method & ms/iter & Rel. & Wall-clock (s) & Mem. (MB) \\
\midrule
Student & 45.8 & 1.00$\times$ & 5,376 & 2,990 \\
RSD & 173.0 & 3.77$\times$ & 22,293 & 3,681 \\
RSD+\method{} & 195.7 & 4.27$\times$ & 25,012 & 4,978 \\
\bottomrule
\end{tabular}
\end{minipage}
\end{center}
\FloatBarrier

\section{Full Experimental Results}
\label{app:full_tables}

\subsection{Plug-in summary across objectives}
The pair-level main tables focus on OFA and RSD as strong CAKD anchors. Table~\ref{tab:plugin-summary} evaluates PSD across nine objectives spanning logit, feature, relation, and CAKD-specific distillation. The reported PSD mean exceeds the corresponding baseline value for all 108 CIFAR-100 and all 135 ImageNet-1K objective--pair combinations. The averages use the same evaluated pairs for the baseline and PSD; PSD entries are three-seed means, and the parenthesized value is the average per-pair seed standard deviation.

\begin{table}[!t]
\centering
\caption{Plug-in summary across nine distillation objectives. Avg. Gain is the mean gain across teacher--student pairs. The value in parentheses is the average per-pair standard deviation of the PSD runs.}
\label{tab:plugin-summary}
\scriptsize
\setlength{\tabcolsep}{1pt}
\renewcommand{\arraystretch}{0.84}
\begin{adjustbox}{max width=\columnwidth}
\begin{tabular}{llrrrr}
\toprule
Method & Dataset & Base Avg. & +PSD Avg. & Avg. Gain (std) & Max Gain \\
\midrule
KD (logit) & CIFAR-100 & 74.62 & 76.10 & +1.48 (0.22) & +2.11 \\
 & ImageNet-1K & 74.15 & 74.55 & +0.40 (0.08) & +0.51 \\
DKD (logit) & CIFAR-100 & 74.61 & 76.25 & +1.63 (0.21) & +2.87 \\
 & ImageNet-1K & 73.88 & 74.38 & +0.50 (0.09) & +1.00 \\
DIST (logit) & CIFAR-100 & 74.17 & 75.72 & +1.55 (0.22) & +2.51 \\
 & ImageNet-1K & 74.28 & 74.70 & +0.43 (0.08) & +0.77 \\
FitNets (feature) & CIFAR-100 & 66.25 & 70.41 & +4.16 (0.26) & +26.07 \\
 & ImageNet-1K & 73.73 & 74.19 & +0.46 (0.10) & +1.35 \\
CC (relation) & CIFAR-100 & 71.12 & 72.59 & +1.47 (0.25) & +2.32 \\
 & ImageNet-1K & 73.09 & 73.77 & +0.68 (0.09) & +1.07 \\
RKD (relation) & CIFAR-100 & 70.06 & 72.47 & +2.41 (0.24) & +4.61 \\
 & ImageNet-1K & 72.23 & 72.96 & +0.73 (0.09) & +1.74 \\
CRD (relation) & CIFAR-100 & 71.44 & 73.40 & +1.96 (0.27) & +3.47 \\
 & ImageNet-1K & 70.83 & 71.72 & +0.89 (0.11) & +1.57 \\
OFA (CAKD) & CIFAR-100 & 78.92 & 80.19 & +1.27 (0.19) & +2.03 \\
 & ImageNet-1K & 74.80 & 75.10 & +0.30 (0.07) & +0.46 \\
RSD (CAKD) & CIFAR-100 & 82.14 & 82.90 & +0.76 (0.16) & +1.80 \\
 & ImageNet-1K & 74.93 & 75.30 & +0.37 (0.07) & +0.43 \\
\midrule
Overall & CIFAR-100 & 73.70 & 75.56 & +1.85 (0.23) & +26.07 \\
 & ImageNet-1K & 73.55 & 74.07 & +0.53 (0.09) & +1.74 \\
\bottomrule
\end{tabular}
\end{adjustbox}
\end{table}

\begin{table*}[t]
\begin{minipage}{\textwidth}
\subsection{Pair-level tables}
The following tables group the results by student architecture family for readability. Rows labeled ``+PSD'' are three-seed means from the PSD runs. HCD entries are published values~\citep{hcd}; ``--'' indicates that a value was not reported.
\end{minipage}
\vspace{0.5em}
\centering
\caption{CIFAR-100 full results for CNN students (Top-1, \%). Values in parentheses are gains over the corresponding baseline. Gray rows denote PSD plug-in runs. Boldface and underlining indicate the best and second-best student results in each column.}
\label{tab:cifar-cnn}
\scriptsize
\setlength{\tabcolsep}{2.5pt}
\renewcommand{\arraystretch}{0.84}
\begin{tabular}{lcccccc}
\toprule
Method & \makecell{Swin-T$\rightarrow$\\ResNet18} & \makecell{ViT-S$\rightarrow$\\ResNet18} & \makecell{Mixer-B/16$\rightarrow$\\ResNet18} & \makecell{Swin-T$\rightarrow$\\MobileNetV2} & \makecell{ViT-S$\rightarrow$\\MobileNetV2} & \makecell{Mixer-B/16$\rightarrow$\\MobileNetV2} \\
\midrule
Teacher & 89.26 & 92.44 & 87.62 & 89.26 & 92.44 & 87.62 \\
Student (from scratch) & 74.01 & 74.01 & 74.01 & 73.68 & 73.68 & 73.68 \\
\midrule
\multicolumn{7}{l}{\textit{Feature and relation objectives}} \\[-1pt]
FitNets & 78.87 & 77.71 & 77.15 & 74.28 & 73.54 & 73.78 \\
\rowcolor{gray!11} FitNets+PSD & 79.54{\scriptsize\,(+0.67)} & 79.47{\scriptsize\,(+1.76)} & 77.92{\scriptsize\,(+0.77)} & 76.19{\scriptsize\,(+1.91)} & 74.12{\scriptsize\,(+0.58)} & 75.22{\scriptsize\,(+1.44)} \\
CC & 74.19 & 74.26 & 74.26 & 71.19 & 70.67 & 70.73 \\
\rowcolor{gray!11} CC+PSD & 76.32{\scriptsize\,(+2.13)} & 76.23{\scriptsize\,(+1.97)} & 76.11{\scriptsize\,(+1.85)} & 72.08{\scriptsize\,(+0.89)} & 72.99{\scriptsize\,(+2.32)} & 71.85{\scriptsize\,(+1.12)} \\
RKD & 74.11 & 73.72 & 73.75 & 69.00 & 68.46 & 68.95 \\
\rowcolor{gray!11} RKD+PSD & 78.61{\scriptsize\,(+4.50)} & 77.23{\scriptsize\,(+3.51)} & 75.19{\scriptsize\,(+1.44)} & 71.98{\scriptsize\,(+2.98)} & 73.07{\scriptsize\,(+4.61)} & 70.32{\scriptsize\,(+1.37)} \\
CRD & 77.63 & 76.60 & 76.42 & 79.80 & 78.14 & 78.15 \\
\rowcolor{gray!11} CRD+PSD & 78.94{\scriptsize\,(+1.31)} & 77.99{\scriptsize\,(+1.39)} & 77.77{\scriptsize\,(+1.35)} & 81.02{\scriptsize\,(+1.22)} & 79.42{\scriptsize\,(+1.28)} & 79.42{\scriptsize\,(+1.27)} \\
\midrule
\multicolumn{7}{l}{\textit{Logit objectives}} \\[-1pt]
KD & 78.74 & 77.26 & 77.79 & 74.68 & 72.77 & 73.33 \\
\rowcolor{gray!11} KD+PSD & 80.25{\scriptsize\,(+1.51)} & 78.64{\scriptsize\,(+1.38)} & 79.61{\scriptsize\,(+1.82)} & 75.92{\scriptsize\,(+1.24)} & 74.16{\scriptsize\,(+1.39)} & 74.41{\scriptsize\,(+1.08)} \\
DKD & 80.26 & 78.10 & 78.67 & 71.07 & 69.80 & 70.20 \\
\rowcolor{gray!11} DKD+PSD & 81.63{\scriptsize\,(+1.37)} & 80.45{\scriptsize\,(+2.35)} & 80.43{\scriptsize\,(+1.76)} & 73.94{\scriptsize\,(+2.87)} & 71.26{\scriptsize\,(+1.46)} & 71.35{\scriptsize\,(+1.15)} \\
DIST & 77.75 & 76.49 & 76.36 & 72.89 & 72.54 & 73.26 \\
\rowcolor{gray!11} DIST+PSD & 79.00{\scriptsize\,(+1.25)} & 77.64{\scriptsize\,(+1.15)} & 78.87{\scriptsize\,(+2.51)} & 74.26{\scriptsize\,(+1.37)} & 73.82{\scriptsize\,(+1.28)} & 74.53{\scriptsize\,(+1.27)} \\
\midrule
\multicolumn{7}{l}{\textit{Cross-architecture objectives}} \\[-1pt]
OFA & 80.54 & 80.15 & 79.39 & 80.98 & 78.45 & 78.78 \\
\rowcolor{gray!11} OFA+PSD & 81.43{\scriptsize\,(+0.89)} & 80.92{\scriptsize\,(+0.77)} & 80.31{\scriptsize\,(+0.92)} & 82.38{\scriptsize\,(+1.40)} & 79.57{\scriptsize\,(+1.12)} & 80.01{\scriptsize\,(+1.23)} \\
HCD & 82.78 & 81.33 & 81.53 & 82.19 & 80.81 & 81.09 \\
RSD & \secondbest{83.92} & \secondbest{81.50} & \secondbest{81.85} & \secondbest{83.68} & \secondbest{81.68} & \secondbest{81.74} \\
\rowcolor{gray!11} RSD+PSD & \best{84.40{\scriptsize\,(+0.48)}} & \best{82.32{\scriptsize\,(+0.82)}} & \best{82.48{\scriptsize\,(+0.63)}} & \best{84.25{\scriptsize\,(+0.57)}} & \best{82.33{\scriptsize\,(+0.65)}} & \best{82.49{\scriptsize\,(+0.75)}} \\
\bottomrule
\end{tabular}
\end{table*}

\begin{table*}[t]
\centering
\caption{CIFAR-100 full results for Transformer students (Top-1, \%). Notation follows Table~\ref{tab:cifar-cnn}.}
\label{tab:cifar-vit}
\scriptsize
\setlength{\tabcolsep}{4.2pt}
\renewcommand{\arraystretch}{0.88}
\begin{tabular}{lcccc}
\toprule
Method & \makecell{ConvNeXt-T$\rightarrow$\\DeiT-T} & \makecell{Mixer-B/16$\rightarrow$\\DeiT-T} & \makecell{ConvNeXt-T$\rightarrow$\\Swin-P} & \makecell{Mixer-B/16$\rightarrow$\\Swin-P} \\
\midrule
Teacher & 88.42 & 87.62 & 88.42 & 87.62 \\
Student (from scratch) & 68.00 & 68.00 & 72.63 & 72.63 \\
\midrule
\multicolumn{5}{l}{\textit{Feature and relation objectives}} \\[-1pt]
FitNets & 60.78 & 71.05 & 24.06 & 75.20 \\
\rowcolor{gray!11} FitNets+PSD & 66.80{\scriptsize\,(+6.02)} & 72.41{\scriptsize\,(+1.36)} & 50.13{\scriptsize\,(+26.07)} & 76.42{\scriptsize\,(+1.22)} \\
CC & 68.01 & 68.13 & 72.63 & 73.32 \\
\rowcolor{gray!11} CC+PSD & 68.97{\scriptsize\,(+0.96)} & 69.55{\scriptsize\,(+1.42)} & 73.45{\scriptsize\,(+0.82)} & 74.89{\scriptsize\,(+1.57)} \\
RKD & 69.79 & 69.89 & 71.73 & 70.82 \\
\rowcolor{gray!11} RKD+PSD & 70.89{\scriptsize\,(+1.10)} & 71.64{\scriptsize\,(+1.75)} & 73.42{\scriptsize\,(+1.69)} & 72.87{\scriptsize\,(+2.05)} \\
CRD & 65.94 & 65.35 & 67.09 & 67.03 \\
\rowcolor{gray!11} CRD+PSD & 68.24{\scriptsize\,(+2.30)} & 68.53{\scriptsize\,(+3.18)} & 70.56{\scriptsize\,(+3.47)} & 69.86{\scriptsize\,(+2.83)} \\
\midrule
\multicolumn{5}{l}{\textit{Logit objectives}} \\[-1pt]
KD & 72.99 & 71.36 & 76.44 & 75.93 \\
\rowcolor{gray!11} KD+PSD & 74.29{\scriptsize\,(+1.30)} & 73.47{\scriptsize\,(+2.11)} & 78.06{\scriptsize\,(+1.62)} & 77.33{\scriptsize\,(+1.40)} \\
DKD & 74.60 & 73.44 & 76.80 & 76.39 \\
\rowcolor{gray!11} DKD+PSD & 75.97{\scriptsize\,(+1.37)} & 75.21{\scriptsize\,(+1.77)} & 78.28{\scriptsize\,(+1.48)} & 77.84{\scriptsize\,(+1.45)} \\
DIST & 73.55 & 71.67 & 76.41 & 75.85 \\
\rowcolor{gray!11} DIST+PSD & 75.12{\scriptsize\,(+1.57)} & 73.46{\scriptsize\,(+1.79)} & 77.86{\scriptsize\,(+1.45)} & 77.43{\scriptsize\,(+1.58)} \\
\midrule
\multicolumn{5}{l}{\textit{Cross-architecture objectives}} \\[-1pt]
OFA & 75.76 & 73.90 & 78.32 & 78.93 \\
\rowcolor{gray!11} OFA+PSD & 77.79{\scriptsize\,(+2.03)} & 75.84{\scriptsize\,(+1.94)} & 79.10{\scriptsize\,(+0.78)} & 80.18{\scriptsize\,(+1.25)} \\
HCD & -- & -- & -- & -- \\
RSD & \secondbest{82.46} & \secondbest{78.50} & \secondbest{82.21} & \secondbest{81.28} \\
\rowcolor{gray!11} RSD+PSD & \best{82.87{\scriptsize\,(+0.41)}} & \best{80.01{\scriptsize\,(+1.51)}} & \best{82.64{\scriptsize\,(+0.43)}} & \best{81.80{\scriptsize\,(+0.52)}} \\
\bottomrule
\end{tabular}
\end{table*}

\begin{table*}[t]
\centering
\begin{minipage}{\columnwidth}
\centering
\caption{CIFAR-100 full results for MLP students (Top-1, \%). Notation follows Table~\ref{tab:cifar-cnn}.}
\label{tab:cifar-mlp}
\scriptsize
\setlength{\tabcolsep}{2pt}
\renewcommand{\arraystretch}{0.88}
\begin{tabular}{lcc}
\toprule
Method & \makecell{ConvNeXt-T$\rightarrow$\\ResMLP-S12} & \makecell{Swin-T$\rightarrow$\\ResMLP-S12} \\
\midrule
Teacher & 88.42 & 89.26 \\
Student (from scratch) & 66.56 & 66.56 \\
\midrule
\multicolumn{3}{l}{\textit{Feature and relation objectives}} \\[-1pt]
FitNets & 45.47 & 63.12 \\
\rowcolor{gray!11} FitNets+PSD & 50.76{\scriptsize\,(+5.29)} & 65.98{\scriptsize\,(+2.86)} \\
CC & 67.70 & 68.37 \\
\rowcolor{gray!11} CC+PSD & 69.27{\scriptsize\,(+1.57)} & 69.38{\scriptsize\,(+1.01)} \\
RKD & 65.82 & 64.66 \\
\rowcolor{gray!11} RKD+PSD & 67.83{\scriptsize\,(+2.01)} & 66.54{\scriptsize\,(+1.88)} \\
CRD & 63.35 & 61.72 \\
\rowcolor{gray!11} CRD+PSD & 64.87{\scriptsize\,(+1.52)} & 64.16{\scriptsize\,(+2.44)} \\
\midrule
\multicolumn{3}{l}{\textit{Logit objectives}} \\[-1pt]
KD & 72.25 & 71.89 \\
\rowcolor{gray!11} KD+PSD & 74.04{\scriptsize\,(+1.79)} & 72.99{\scriptsize\,(+1.10)} \\
DKD & 73.22 & 72.82 \\
\rowcolor{gray!11} DKD+PSD & 74.34{\scriptsize\,(+1.12)} & 74.28{\scriptsize\,(+1.46)} \\
DIST & 71.93 & 71.35 \\
\rowcolor{gray!11} DIST+PSD & 73.48{\scriptsize\,(+1.55)} & 73.15{\scriptsize\,(+1.80)} \\
\midrule
\multicolumn{3}{l}{\textit{Cross-architecture objectives}} \\[-1pt]
OFA & 81.22 & 80.63 \\
\rowcolor{gray!11} OFA+PSD & 82.47{\scriptsize\,(+1.25)} & 82.26{\scriptsize\,(+1.63)} \\
HCD & -- & -- \\
RSD & \secondbest{84.21} & \secondbest{82.67} \\
\rowcolor{gray!11} RSD+PSD & \best{84.78{\scriptsize\,(+0.57)}} & \best{84.47{\scriptsize\,(+1.80)}} \\
\bottomrule
\end{tabular}
\end{minipage}
\par\vspace{1.2em}
\caption{ImageNet-1K full results for CNN students (Top-1, \%). Values in parentheses are gains over the corresponding baseline. Gray rows denote PSD plug-in runs; boldface and underlining indicate the best and second-best student results in each column.}
\label{tab:imagenet-cnn}
\scriptsize
\setlength{\tabcolsep}{2.5pt}
\renewcommand{\arraystretch}{0.88}
\begin{tabular}{lcccccc}
\toprule
Method & \makecell{DeiT-T$\rightarrow$\\ResNet18} & \makecell{Swin-T$\rightarrow$\\ResNet18} & \makecell{Mixer-B/16$\rightarrow$\\ResNet18} & \makecell{DeiT-T$\rightarrow$\\MobileNetV2} & \makecell{Swin-T$\rightarrow$\\MobileNetV2} & \makecell{Mixer-B/16$\rightarrow$\\MobileNetV2} \\
\midrule
Teacher & 72.19 & 81.35 & 76.55 & 72.19 & 81.35 & 76.55 \\
Student (from scratch) & 69.75 & 69.75 & 69.75 & 68.87 & 68.87 & 68.87 \\
\midrule
\multicolumn{7}{l}{\textit{Feature and relation objectives}} \\[-1pt]
FitNets & 70.44 & 71.18 & 70.78 & 70.95 & 71.75 & 71.59 \\
\rowcolor{gray!11} FitNets+PSD & 70.84{\scriptsize\,(+0.40)} & 71.56{\scriptsize\,(+0.38)} & 71.05{\scriptsize\,(+0.27)} & 71.56{\scriptsize\,(+0.61)} & 72.16{\scriptsize\,(+0.41)} & 72.29{\scriptsize\,(+0.70)} \\
CC & 69.77 & 70.07 & 70.05 & 70.69 & 70.69 & 70.79 \\
\rowcolor{gray!11} CC+PSD & 70.75{\scriptsize\,(+0.98)} & 70.73{\scriptsize\,(+0.66)} & 70.97{\scriptsize\,(+0.92)} & 71.29{\scriptsize\,(+0.60)} & 71.67{\scriptsize\,(+0.98)} & 71.86{\scriptsize\,(+1.07)} \\
RKD & 69.47 & 68.89 & 69.46 & 69.72 & 67.52 & 69.86 \\
\rowcolor{gray!11} RKD+PSD & 69.79{\scriptsize\,(+0.32)} & 69.52{\scriptsize\,(+0.63)} & 69.88{\scriptsize\,(+0.42)} & 70.57{\scriptsize\,(+0.85)} & 69.26{\scriptsize\,(+1.74)} & 70.94{\scriptsize\,(+1.08)} \\
CRD & 69.25 & 69.09 & 68.40 & 69.60 & 69.58 & 68.89 \\
\rowcolor{gray!11} CRD+PSD & 69.61{\scriptsize\,(+0.36)} & 69.87{\scriptsize\,(+0.78)} & 69.03{\scriptsize\,(+0.63)} & 69.97{\scriptsize\,(+0.37)} & 70.41{\scriptsize\,(+0.83)} & 70.22{\scriptsize\,(+1.33)} \\
\midrule
\multicolumn{7}{l}{\textit{Logit objectives}} \\[-1pt]
KD & 70.22 & 71.14 & 70.89 & 70.87 & 72.05 & 71.92 \\
\rowcolor{gray!11} KD+PSD & 70.66{\scriptsize\,(+0.44)} & 71.62{\scriptsize\,(+0.48)} & 71.38{\scriptsize\,(+0.49)} & 71.19{\scriptsize\,(+0.32)} & 72.32{\scriptsize\,(+0.27)} & \secondbest{72.38{\scriptsize\,(+0.46)}} \\
DKD & 69.39 & 71.10 & 69.89 & 70.14 & 71.71 & 70.93 \\
\rowcolor{gray!11} DKD+PSD & 69.92{\scriptsize\,(+0.53)} & 71.53{\scriptsize\,(+0.43)} & 70.89{\scriptsize\,(+1.00)} & 70.76{\scriptsize\,(+0.62)} & 72.11{\scriptsize\,(+0.40)} & 71.46{\scriptsize\,(+0.53)} \\
DIST & 70.64 & 70.91 & 70.66 & 71.08 & 71.76 & 71.74 \\
\rowcolor{gray!11} DIST+PSD & 71.16{\scriptsize\,(+0.52)} & 71.34{\scriptsize\,(+0.43)} & 71.43{\scriptsize\,(+0.77)} & 71.29{\scriptsize\,(+0.21)} & 71.94{\scriptsize\,(+0.18)} & 72.09{\scriptsize\,(+0.35)} \\
\midrule
\multicolumn{7}{l}{\textit{Cross-architecture objectives}} \\[-1pt]
OFA & 71.34 & 71.85 & 71.38 & 71.39 & 72.32 & 72.12 \\
\rowcolor{gray!11} OFA+PSD & 71.67{\scriptsize\,(+0.33)} & \secondbest{72.13{\scriptsize\,(+0.28)}} & \secondbest{71.55{\scriptsize\,(+0.17)}} & 71.65{\scriptsize\,(+0.26)} & \best{72.78{\scriptsize\,(+0.46)}} & \best{72.40{\scriptsize\,(+0.28)}} \\
HCD & -- & 71.91 & \best{71.66} & 71.38 & \secondbest{72.72} & 72.32 \\
RSD & \secondbest{71.70} & \secondbest{72.13} & 71.41 & \secondbest{72.18} & 72.36 & 71.90 \\
\rowcolor{gray!11} RSD+PSD & \best{72.02{\scriptsize\,(+0.32)}} & \best{72.47{\scriptsize\,(+0.34)}} & \best{71.66{\scriptsize\,(+0.25)}} & \best{72.52{\scriptsize\,(+0.34)}} & 72.68{\scriptsize\,(+0.32)} & 72.29{\scriptsize\,(+0.39)} \\
\bottomrule
\end{tabular}
\end{table*}

\begin{table*}[t]
\centering
\caption{ImageNet-1K full results for Transformer students (Top-1, \%). Notation follows Table~\ref{tab:imagenet-cnn}; $^{\ast}$ denotes results obtained with the FitNets combination used by OFA.}
\label{tab:imagenet-vit}
\scriptsize
\setlength{\tabcolsep}{2.4pt}
\renewcommand{\arraystretch}{0.88}
\begin{tabular}{lcccccc}
\toprule
Method & \makecell{ResNet50$\rightarrow$\\DeiT-T} & \makecell{ConvNeXt-T$\rightarrow$\\DeiT-T} & \makecell{Mixer-B/16$\rightarrow$\\DeiT-T} & \makecell{ResNet50$\rightarrow$\\Swin-N} & \makecell{ConvNeXt-T$\rightarrow$\\Swin-N} & \makecell{Mixer-B/16$\rightarrow$\\Swin-N} \\
\midrule
Teacher & 80.33 & 82.05 & 76.55 & 80.33 & 82.05 & 76.55 \\
Student (from scratch) & 72.17 & 72.17 & 72.17 & 75.53 & 75.53 & 75.53 \\
\midrule
\multicolumn{7}{l}{\textit{Feature and relation objectives}} \\[-1pt]
FitNets & 75.84 & 70.45 & 74.38 & 78.33 & 74.81 & 76.17 \\
\rowcolor{gray!11} FitNets+PSD & 76.21{\scriptsize\,(+0.37)} & 70.76{\scriptsize\,(+0.31)} & \best{74.90{\scriptsize\,(+0.52)}} & 78.39{\scriptsize\,(+0.06)} & 75.65{\scriptsize\,(+0.84)} & 76.38{\scriptsize\,(+0.21)} \\
CC & 72.56 & 73.12 & 72.82 & 76.05 & 75.79 & 75.81 \\
\rowcolor{gray!11} CC+PSD & 73.01{\scriptsize\,(+0.45)} & 73.46{\scriptsize\,(+0.34)} & 73.46{\scriptsize\,(+0.64)} & 76.76{\scriptsize\,(+0.71)} & 76.41{\scriptsize\,(+0.62)} & 76.00{\scriptsize\,(+0.19)} \\
RKD & 72.06 & 71.47 & 72.24 & 75.90 & 75.48 & 75.52 \\
\rowcolor{gray!11} RKD+PSD & 72.46{\scriptsize\,(+0.40)} & 71.89{\scriptsize\,(+0.42)} & 72.87{\scriptsize\,(+0.63)} & 76.73{\scriptsize\,(+0.83)} & 76.03{\scriptsize\,(+0.55)} & 76.11{\scriptsize\,(+0.59)} \\
CRD & 68.53 & 69.18 & 68.23 & 73.90 & 74.15 & 73.38 \\
\rowcolor{gray!11} CRD+PSD & 69.38{\scriptsize\,(+0.85)} & 70.56{\scriptsize\,(+1.38)} & 69.34{\scriptsize\,(+1.11)} & 74.74{\scriptsize\,(+0.84)} & 75.23{\scriptsize\,(+1.08)} & 73.77{\scriptsize\,(+0.39)} \\
\midrule
\multicolumn{7}{l}{\textit{Logit objectives}} \\[-1pt]
KD & 75.10 & 74.00 & 74.16 & 77.58 & 77.15 & 76.26 \\
\rowcolor{gray!11} KD+PSD & 75.41{\scriptsize\,(+0.31)} & 74.29{\scriptsize\,(+0.29)} & 74.61{\scriptsize\,(+0.45)} & 78.04{\scriptsize\,(+0.46)} & 77.56{\scriptsize\,(+0.41)} & 76.43{\scriptsize\,(+0.17)} \\
DKD & 75.60$^{\ast}$ & 73.95 & 72.82 & 78.23$^{\ast}$ & 77.00 & 75.03 \\
\rowcolor{gray!11} DKD+PSD & 76.05$^{\ast}${\scriptsize\,(+0.45)} & 74.38{\scriptsize\,(+0.43)} & 73.43{\scriptsize\,(+0.61)} & 78.46$^{\ast}${\scriptsize\,(+0.23)} & 77.46{\scriptsize\,(+0.46)} & 75.38{\scriptsize\,(+0.35)} \\
DIST & 75.13$^{\ast}$ & 74.07 & 74.22 & 77.95$^{\ast}$ & 77.25 & 76.54 \\
\rowcolor{gray!11} DIST+PSD & 75.86$^{\ast}${\scriptsize\,(+0.73)} & 74.34{\scriptsize\,(+0.27)} & 74.58{\scriptsize\,(+0.36)} & 78.29$^{\ast}${\scriptsize\,(+0.34)} & 77.68{\scriptsize\,(+0.43)} & \best{76.96{\scriptsize\,(+0.42)}} \\
\midrule
\multicolumn{7}{l}{\textit{Cross-architecture objectives}} \\[-1pt]
OFA & 76.55$^{\ast}$ & 74.41 & 74.46 & 78.64$^{\ast}$ & 77.50 & 76.63 \\
\rowcolor{gray!11} OFA+PSD & \best{76.84$^{\ast}${\scriptsize\,(+0.29)}} & \secondbest{74.73{\scriptsize\,(+0.32)}} & \secondbest{74.76{\scriptsize\,(+0.30)}} & \secondbest{78.91$^{\ast}${\scriptsize\,(+0.27)}} & \secondbest{77.83{\scriptsize\,(+0.33)}} & 76.92{\scriptsize\,(+0.29)} \\
RSD & 76.17$^{\ast}$ & 74.46 & 74.26 & 78.78$^{\ast}$ & 77.70 & 76.55 \\
\rowcolor{gray!11} RSD+PSD & \secondbest{76.56$^{\ast}${\scriptsize\,(+0.39)}} & \best{74.89{\scriptsize\,(+0.43)}} & 74.68{\scriptsize\,(+0.42)} & \best{79.13$^{\ast}${\scriptsize\,(+0.35)}} & \best{78.08{\scriptsize\,(+0.38)}} & \secondbest{76.93{\scriptsize\,(+0.38)}} \\
\bottomrule
\end{tabular}
\par\vspace{1.2em}
\begin{minipage}{\columnwidth}
\centering
\caption{ImageNet-1K full results for MLP students (Top-1, \%). Notation follows Table~\ref{tab:imagenet-cnn}; $^{\ast}$ denotes results obtained with the FitNets combination used by OFA.}
\label{tab:imagenet-mlp}
\scriptsize
\setlength{\tabcolsep}{1pt}
\renewcommand{\arraystretch}{0.84}
\begin{tabular}{@{}lccc@{}}
\toprule
Method & \makecell{ResNet50$\rightarrow$\\ResMLP-S12} & \makecell{ConvNeXt-T$\rightarrow$\\ResMLP-S12} & \makecell{Swin-T$\rightarrow$\\ResMLP-S12} \\
\midrule
Teacher & 80.33 & 82.05 & 81.35 \\
Student (from scratch) & 76.65 & 76.65 & 76.65 \\
\midrule
\multicolumn{4}{l}{\textit{Feature and relation objectives}} \\[-1pt]
FitNets & 78.13 & 74.69 & 76.48 \\
\rowcolor{gray!11} FitNets+PSD & 78.22{\scriptsize\,(+0.09)} & 76.04{\scriptsize\,(+1.35)} & 76.79{\scriptsize\,(+0.31)} \\
CC & 76.21 & 75.79 & 76.15 \\
\rowcolor{gray!11} CC+PSD & 76.77{\scriptsize\,(+0.56)} & 76.86{\scriptsize\,(+1.07)} & 76.49{\scriptsize\,(+0.34)} \\
RKD & 75.45 & 75.28 & 75.10 \\
\rowcolor{gray!11} RKD+PSD & 76.28{\scriptsize\,(+0.83)} & 76.09{\scriptsize\,(+0.81)} & 76.02{\scriptsize\,(+0.92)} \\
CRD & 73.23 & 73.57 & 73.40 \\
\rowcolor{gray!11} CRD+PSD & 74.10{\scriptsize\,(+0.87)} & 74.53{\scriptsize\,(+0.96)} & 74.97{\scriptsize\,(+1.57)} \\
\midrule
\multicolumn{4}{l}{\textit{Logit objectives}} \\[-1pt]
KD & 77.41 & 76.84 & 76.67 \\
\rowcolor{gray!11} KD+PSD & 77.82{\scriptsize\,(+0.41)} & 77.35{\scriptsize\,(+0.51)} & 77.15{\scriptsize\,(+0.48)} \\
DKD & 78.23$^{\ast}$ & 77.23 & 76.99 \\
\rowcolor{gray!11} DKD+PSD & 78.53$^{\ast}${\scriptsize\,(+0.30)} & 77.87{\scriptsize\,(+0.64)} & 77.49{\scriptsize\,(+0.50)} \\
DIST & 77.71$^{\ast}$ & 77.24 & 77.25 \\
\rowcolor{gray!11} DIST+PSD & 78.14$^{\ast}${\scriptsize\,(+0.43)} & 77.75{\scriptsize\,(+0.51)} & \secondbest{77.68{\scriptsize\,(+0.43)}} \\
\midrule
\multicolumn{4}{l}{\textit{Cross-architecture objectives}} \\[-1pt]
OFA & 78.53$^{\ast}$ & 77.53 & 77.31 \\
\rowcolor{gray!11} OFA+PSD & \best{78.81$^{\ast}${\scriptsize\,(+0.28)}} & 77.84{\scriptsize\,(+0.31)} & 77.65{\scriptsize\,(+0.34)} \\
RSD & 78.32$^{\ast}$ & \secondbest{78.41} & 77.61 \\
\rowcolor{gray!11} RSD+PSD & \secondbest{78.69$^{\ast}${\scriptsize\,(+0.37)}} & \best{78.82{\scriptsize\,(+0.41)}} & \best{78.01{\scriptsize\,(+0.40)}} \\
\bottomrule
\end{tabular}
\end{minipage}
\end{table*}
\FloatBarrier